\documentclass[ASNA,twocolumn]{USG} 
\usepackage{anyfontsize} %

\usepackage{colortbl}   
\usepackage{xcolor}     

\usepackage{steinmetz}
\graphicspath{{./images/}}

\DeclareMathOperator*{\argmin}{arg\,min}

\articletype{RESEARCH ARTICLE}%

\received{XX Month 2026}
\revised{XX Month Year}
\accepted{XX Month Year}
\journal{ }
\volume{0}
\copyyear{Year}
\startpage{1}
\articledoi{10.1002/0000}

\begin{document}
\title{Design, Shape Sensing and Control of an AGF-Integrated Hybrid Robotic Cannula for Neurosurgery}
\transtitle{Design, Shape Sensing and Control of an AGF-Integrated Hybrid Robotic Cannula for Neurosurgery}
\subtranstitle{trans-subtitle}

\author[1,2]{Junyan Yan}
\author[1,2]{Gang Zhang}

\author[2]{Yiang Lu}
\author[2]{Jibiao Chen}

\author[2]{Yufu Qiu}

\author[2]{Zhenyu Liu}

\author[4]{George Kwok Chu Wong}

\author[2,3]{Yun-Hui Liu}
\author[1,2,3]{Shing Shin Cheng}

\authormark{Yan \textsc{et al.}}
\titlemark{Design, Shape Sensing and Control of an AGF-Integrated Hybrid Robotic Cannula for Neurosurgery}

\address[1]{Curve Robotics Limited, Hong Kong}
\address[2]{T-stone Robotics Institute (CURI), Department of Mechanical and Automation Engineering, The Chinese University of Hong Kong, Hong Kong.}
\address[3]{Shun Hing Institute of Advanced Engineering and Multi-Scale Medical Robotics Center, Hong Kong}
\address[4]{Division of Neurosurgery, Department of Surgery, The Chinese University of Hong Kong.}

\corres{Shing Shin Cheng (\email{sscheng@cuhk.edu.hk})}

\presentaddress{This is sample for present address text this is sample for present address text.}

\keywords{Continuum surgical robots | System integration | Shape sensing | Neurosurgery}

\transkeywords{Continuum surgical robots | System integration | Shape sensing | Neurosurgery}

\abstract[ABSTRACT]{Minimally invasive neurosurgery, such as intracerebral hemorrhage (ICH) evacuation, demands slender instruments with distal dexterity, yet few continuum surgical robots (CSRs) combine a millimeter-scale diameter with real-time shape feedback and closed-loop shape control. In this paper, a 2.2~mm hybrid robotic cannula (HRC) with a 0.85~mm working channel is presented, combining a pre-curved tube for follow-the-leader (FTL) motion with a cable-driven notched tip for dexterous manipulation. The cannula is designed with contact-aided notches and $45^{\circ}$ cable routing to prevent overstrain and bending-back, and is driven by a compact actuation system. An all-grating-fiber (AGF) shape sensor is integrated, with extended Kalman filter-based curvature estimation, shape reconstruction for an off-centered fiber in an initially curved cannula, and sequential calibration. Using the real-time shape feedback, a task-dependent control framework is proposed, comprising a variable-length shape controller for FTL navigation without configuration-space planning and a hybrid tip-position controller with Gaussian process regression (GPR) compensation for distal manipulation. Experiments showed a mean shape-sensing error below 0.7~mm and FTL shape deviations below 3~mm, while GPR compensation reduced the maximum tip-tracking error by 63\% and 32\% in free space and a brain phantom, respectively. Teleoperated phantom ICH evacuation demonstrated system feasibility.}

\copyright{Copyright Statement
\\[5pt]
  ©  2026 XXXX}


\maketitle

\section{Introduction}

Advanced robotic instruments with small size and enhanced dexterity are highly demanded in neurosurgery due to the confined and delicate nature of the brain~\cite{wang2017introduction}. When the lesion is located deep in the brain, a surgical corridor has to be created through healthy brain tissue, which may damage critical brain structures and lead to neurological deficits~\cite{price2023using}. Intracerebral hemorrhage (ICH) is a representative example. The recent ENRICH trial showed that early minimally invasive hematoma evacuation improved 180-day functional outcomes compared with medical management alone, particularly for lobar hemorrhages~\cite{pradilla2024trial}, and robot-assisted surgery has been regarded as a promising direction for further improving ICH treatment~\cite{wu2023surgical}. However, the straight and rigid instruments used in current minimally invasive approaches offer limited distal dexterity, compromising the accuracy and completeness of the treatment~\cite{musa2022minimally}.

Continuum surgical robots (CSRs) have been explored for neurosurgical procedures owing to their enhanced distal workspace and obstacle avoidance capability~\cite{gao2019continuum,kim2017toward,gilday2025rigid}. CSRs with distal steerable segments have shown more precise manipulation, increased lesion coverage, and reduced invasiveness owing to their distal dexterity and millimeter-scale size. Chitalia \textit{et al.}~\cite{chitalia2020modeling} developed a 2-segment notched tube robot for pediatric neurosurgery, which can be steered into a planar S-shaped configuration to create a hole at the floor of the third ventricle under endoscopic guidance without puncturing surrounding blood vessels. Eastwood \textit{et al.}~\cite{eastwood2020steerable} proposed a steerable neuroendoscopic instrument with increased stiffness for tumor biopsy without pivoting the rigid endoscope, thereby reducing brain trauma. Building on tendon-driven joints, Qi \textit{et al.}~\cite{qi2025development} developed a single-port, dual-arm robotically steerable endoscope for neurosurgical applications, and a preclinical user study showed that a steerable robotic neuroendoscope tool reduced the overall endoscope movement volume, a source of parenchymal injury, compared with a standard rigid tool~\cite{yamamoto2024preclinical}. For ICH evacuation, concentric tube robots (CTRs) with one pre-curved inner tube have substantially improved aspiration completeness~\cite{burgner2013debulking,granna2019computer}. More recently, an MR-conditional CTR built from plastic tubes was evaluated in MR-guided phantom evacuation~\cite{gunderman2023non}, a skull-mounted aiming device for such systems was tested in an ex vivo ovine head~\cite{gunderman2024toward}, and CTR geometry and insertion paths were optimized to minimize the risk of damaging white matter tracts~\cite{huang2024optimal}. However, these CSRs rely on a rigid and straight body with only a distal dexterous segment, which may offset their benefits when critical brain structures lie along the straight access path~\cite{zan2012endoscopic}.

Multi-segment CSRs, which are inherently capable of follow-the-leader (FTL) motion along a curved path, have been investigated to generate non-linear insertion trajectories that avoid blood vessels and critical brain structures. A cable-driven CSR with six flexible sections was developed for combined endoscopic third ventriculostomy and tumor biopsy~\cite{gao2019continuum}, and an MRI-compatible 3-segment CSR driven by six cables was developed to follow non-linear trajectories toward deep brain tumors~\cite{kim2017toward}. However, the inter-segment coupling induced by cable actuation degrades their motion accuracy, and the lack of real-time shape feedback hinders their closed-loop control. Multi-tube CTRs, whose pre-curved tubes are optimized according to the patient's anatomy, can also generate collision-free curved trajectories around critical brain structures~\cite{yang2019design,bergeles2015concentric}. Although these CTRs are simple to fabricate and actuate, large distal curvature is difficult to achieve due to the strain limit of superelastic nickel--titanium (Nitinol) tubes~\cite{zhang2025concentric}, and their potential kinematic instability~\cite{gilbert2015elastic} raises safety concerns for delicate brain tissue. To combine the complementary strengths of different mechanisms, hybrid continuum robots that integrate multiple design or actuation strategies within a single architecture have attracted increasing attention~\cite{ozdemir2026hybrid}. For instance, the tendon-actuated concentric tube endonasal robot (TACTER) nests two independently bendable tendon-actuated robots, and the axial translation of the inner robot within the outer one enables FTL motion, as demonstrated in a human cadaver~\cite{yamamoto2025tendon}. Nevertheless, closing the control loop on the shape of such slender continuum robots remains challenging and calls for accurate, real-time shape sensing.

Fiber Bragg grating (FBG) sensors are well suited for shape sensing of CSRs owing to their small size and freedom from line-of-sight requirements. Recent studies have embedded large-deflection FBG sensors in the wall lumens of continuum manipulators~\cite{amirkhani2023design}, accounted for actuator velocity effects in FBG-based shape sensing~\cite{amirkhani2025shape}, and estimated manipulator shapes directly from FBG wavelengths using uncertainty-aware deep neural networks~\cite{schwarz2024uncertainty}. For tubular robots with pre-shaped components, a single optical frequency domain reflectometry (OFDR) fiber bonded to a flat Nitinol wire has been routed through a concentric tube steerable drilling robot for shape sensing~\cite{kulkarni2026single}. On the control side, FBG shape feedback has enabled learning-based adaptive 3-D shape control of unmodeled continuum and soft robots~\cite{lu2024adaptive}, approximate FTL motion has been formulated as a shape control problem for CTRs~\cite{xu2024shape}, and data-efficient learning control based on localized Gaussian process regression (GPR) has been developed for continuum robots in constrained environments~\cite{mo2024data}. Nevertheless, to the best of our knowledge, real-time proprioceptive shape feedback has rarely been used to achieve both FTL navigation and distal manipulation on a millimeter-scale neurosurgical CSR, particularly one with an initially curved body and an off-centered sensing fiber.

To achieve both non-linear path insertion and dexterous tip manipulation without significant inter-segment motion coupling, we previously developed a hybrid continuum robotic cannula for CT-guided ICH evacuation that combined a patient-specific pre-curved inner tube with a cable-driven notched tip~\cite{yan2022continuum}. That design demonstrated distal dexterity, planar C-shaped FTL capability, and limited inter-segment coupling. However, it was restricted to planar C-shaped FTL trajectories that required prior configuration-space motion planning to coordinate the insertion distance and tip bending within the pre-curved plane. Distal manipulation was performed solely by the flexible tip with the translational degree of freedom fixed, confining operation to a reduced workspace. In addition, high-frequency and precise intraoperative shape feedback was left as future work, and the monolithic fabrication and bulky actuation system limited robustness and close-to-clinical usability.

This paper presents a novel all-grating-fiber (AGF)-integrated hybrid robotic cannula (HRC) that overcomes these limitations. The cannula is redesigned for improved mechanical robustness and clinical practicality, integrated with a complete proprioceptive shape-sensing solution, and equipped with a new task-dependent control framework that closes the control loop with real-time shape feedback. Sub-millimeter shape-sensing accuracy and stable closed-loop performance are demonstrated in free space and a brain phantom, and the system’s feasibility is shown through teleoperated ICH evacuation.

The major contributions of this work can be summarized as: 
{
\begin{enumerate} 
\item  A novel 2.2 mm AGF-integrated hybrid continuum robotic cannula that simultaneously enables spatial follow-the-leader navigation and dexterous distal manipulation across the full operational space under real-time shape feedback—expanding beyond the planar, planning-dependent, tip-only operation of our prior hybrid design~\cite{yan2022continuum} and the limited closed-loop capability of most small-diameter continuum robots for neurosurgery.
\item A complete proprioceptive shape-sensing solution that delivers sub-millimeter accuracy on initially curved continuum robots with an off-centered multi-core AGF and OFDR interrogation, two conditions seldom addressed together in prior FBG-based solutions, together with the strain-curvature estimation, shape reconstruction, and sequential calibration procedures required for closed-loop use.
\item Design of a new task-dependent motion control framework that leverages the real-time shape feedback, comprising a variable-length shape controller (VLSC) for spatial follow-the-leader navigation without prior configuration-space planning and a hybrid tip-position controller (HTPC) for dexterous distal manipulation across the full operational space of the hybrid robotic cannula with Gaussian-process regression compensation. 
\end{enumerate}
}

The rest of this paper is organized as follows. Section 2 provides a comprehensive exposition of the mechanical design of the proposed robotic cannula system. Section 3 introduces a systematic solution for cannula shape sensing and Section 4 presents a task-dependent motion control framework in detail. Experimental evaluation results are shown in Section 5, followed by some concluding remarks and future work in Section 6.

\section{Mechanical design }

\subsection{Design Considerations}
\begin{figure*}[t]
    \centering
    \includegraphics[width=\textwidth]{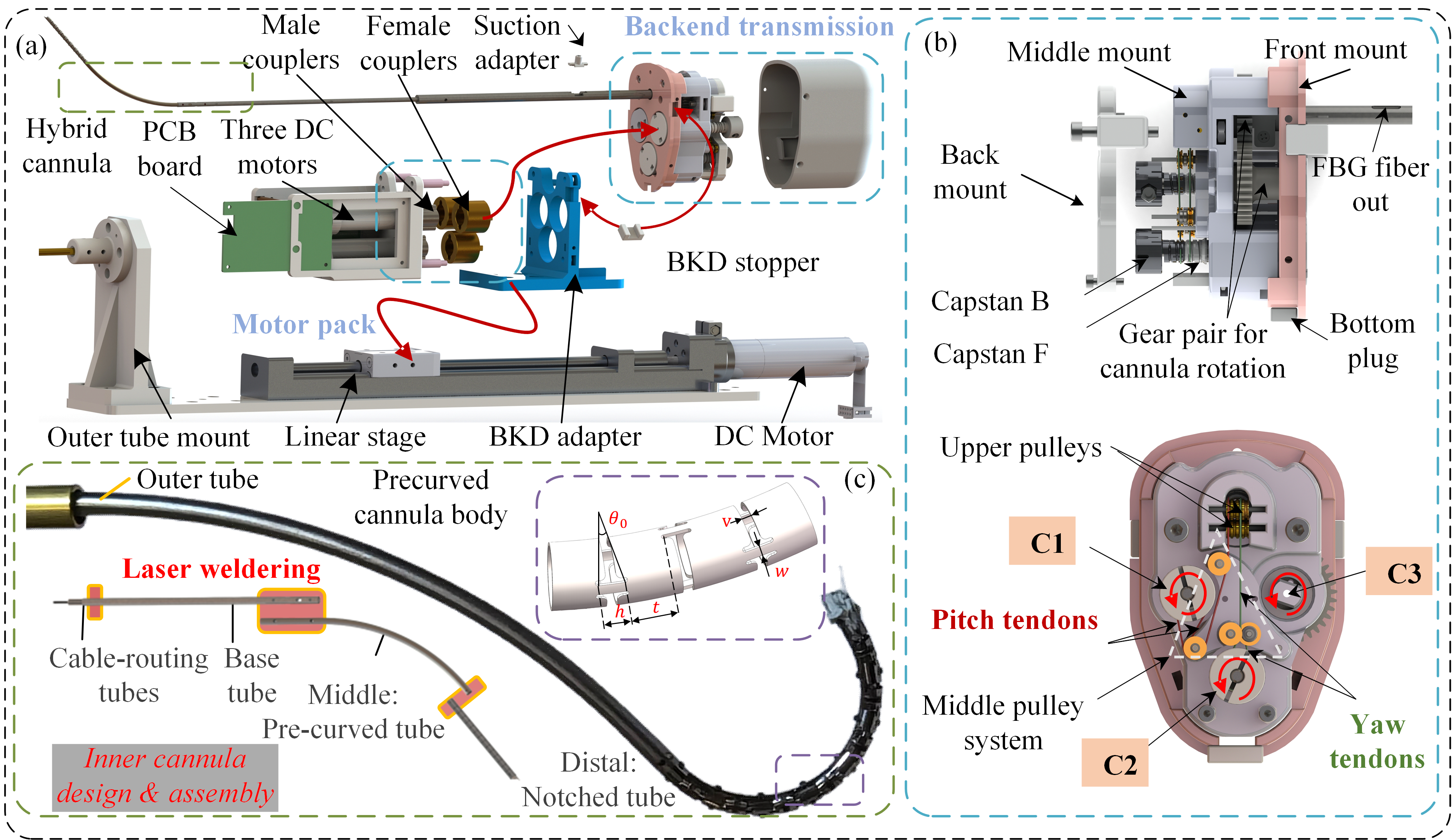}
      \caption{Illustration of the new hybrid robotic cannula design: (a) Hybrid pre-curved robotic cannula. (b) The actuation
unit of HRC. (c) Design and key features of the Continuum surgical robots.}
 \label{cannula}
 \vspace{-1em}
\end{figure*}
{The mechanical designs of previously reported hybrid continuum robots exhibit several limitations that must be addressed to enhance their clinical applicability and robustness, particularly for neurosurgical tasks, such as ICH evacuation. The main limitations and key design considerations for a novel hybrid robotic continuum (HRC) system are discussed below.}


\begin{itemize}
\item \textit{Shape sensor and instruments accommodation}: To enable high-frequency, accurate 3D shape sensing and tip pose estimation ($>30$ Hz), the HRC should integrate fiber Bragg grating (FBG)-sensing technologies,
ensuring safe and precise manipulation in the brain. 
To broaden neurosurgical applicability, it must also provide a continuous inner working channel for instruments (e.g., laser probes, biopsy). 
With an overall cannula diameter $<2.5$~mm, the design should include (i) a working lumen with a diameter $>0.8$~mm and (ii) a dedicated shape-sensing lumen with a diameter $>0.35$~mm for the FBG fiber. The cannula should be disposable, while the FBG fiber should be sterilizable and reusable to minimize cross-infection risk and cost.

\item 
\textit{Cannula design and fabrication}:
{The cannula tip design needs to be improved to provide sufficient robustness and stability, including adequate service life, appropriate stiffness, and reliable maneuverability under external loads. This addressed 
prior failures where proximal notched beams fractured under large-angle bending and where ultra-soft NiTi rope restraint loops yielded short cable-routing lifespans. In parallel, 
the pre-curved body requires improved shape-setting accuracy and a streamlined fabrication process to reduce spring-back and shorten overall manufacturing time.}

\item \textit{Actuation system}:
A compact, lightweight, and modular actuation system is required for seamless integration with robotic arms. Prior drive platforms are bulky and heavy, lack modularity (preventing independent replacement of the cannula, transmission, motors, and sensors in the operating room), and do not support axial rotation of the inner tube, complicating pre-insertion alignment.

\end{itemize}

\subsection{AGF-integrated hybrid robotic cannula }
\begin{figure*}[t]
    \centering
     \includegraphics[width=\textwidth]{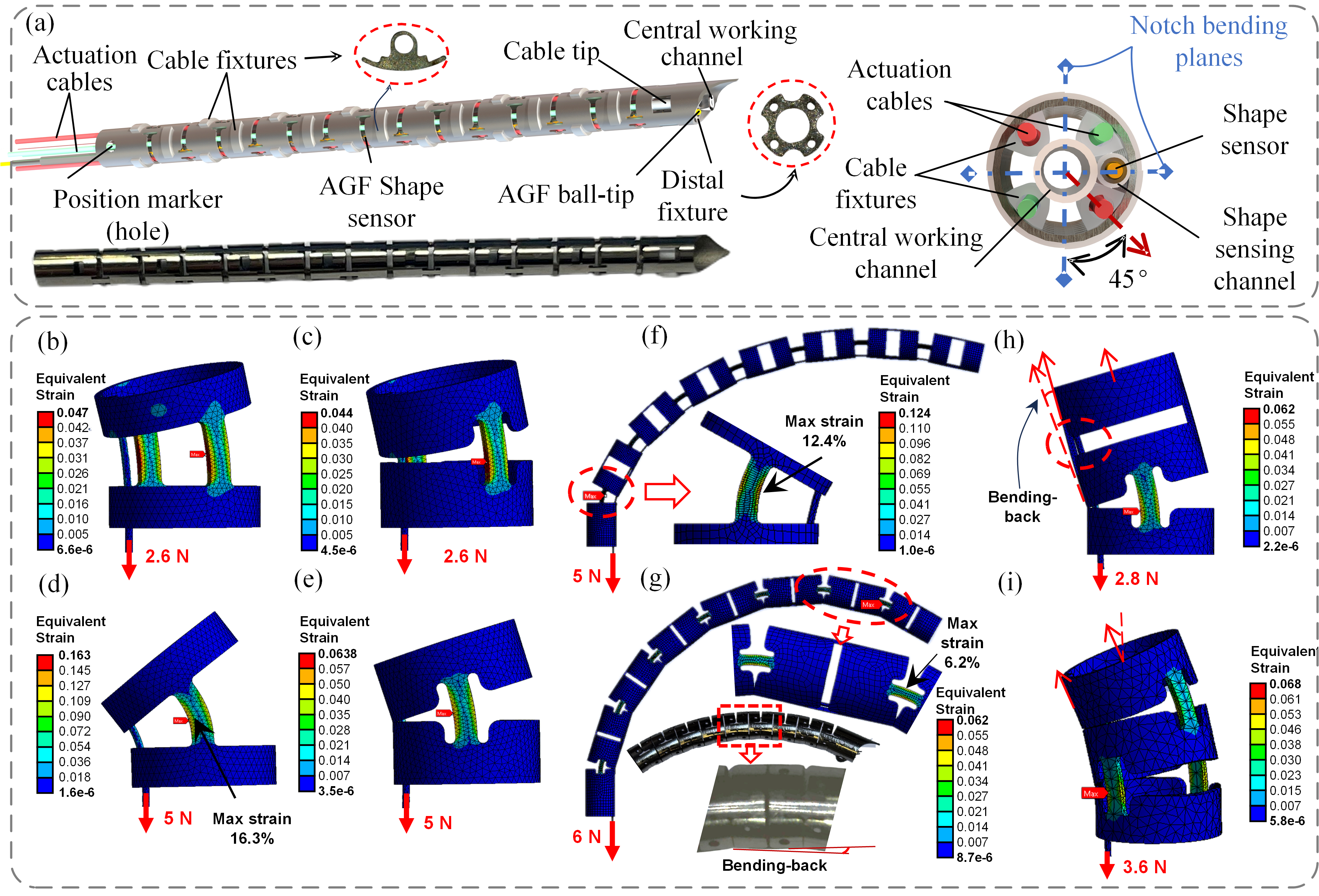}
\caption{Flexible tip design and FEA results. (a) Design of the distal part and integration of sensors. (b)--(e) Strain comparison between a single rectangular notch and a single CAD notch under cable forces of 2.6~N and 5~N. (f)--(g) Bending of the whole notched tubes with rectangular notches (f) and CAD notches (g). (h)--(i) The `bending-back' phenomenon of the CAD notched tube with $0^{\circ}$ cable routing (h) and the improved bending with $45^{\circ}$ cable routing (i).}
    \label{fea}
    
\end{figure*}

To satisfy the aforementioned design considerations, a new FBG-integrated HRC is developed. As shown in Fig.~\ref{cannula} (c), the new HRC features a straight outer tube serving as a trocar, a pre-curved cannula body, and a cable-driven dexterous flexible tip. Different from the continuum cannula in~\cite{yan2022continuum}, the inner tube of the new HRC is composed of three individual segments, namely, a novel notched tube manipulator, a pre-curved Nitinol tube, and a straight base tube rather than a single monolithically fabricated Nitinol tube. As shown in Fig.~\ref{cannula} (c), the three segments with fine-matched outer and inner diameters are nested together and fixed via laser welding (ExactWeld 430 workstation, COHERENT, US). 
Additionally, four stainless steel tubes are equally distributed inside the base tube and robustly attached via the same laser welding system, serving as low-friction channels for routing the actuation cables.

\subsection{Flexible cannula tip design and optimization}
The flexible cannula tip is capable of omnidirectional bending with an almost $180^{\circ}$ maximum bending angle ( See Fig.~\ref{cannula} (a)), controlled by four actuation cables. The backbone of the flexible tip is a super-elastic Nitinol tube with symmetrical notches engraved via femtosecond laser (Starcut Tube, Coherent, US). 
As depicted in Fig.~\ref{cannula} (c) and (a), the notches are distributed symmetrically and equidistantly in two orthogonal planes, transforming the Nitinol tube into a more flexible elastic tube. To address the aforementioned limitations about the cannula design and inspired by~\cite{zhang2021miniature}, contact-aided design (CAD) notch pattern is adopted to prevent all the notch beams from exceeding the allowable maximum strain (approximately $7\%$~\cite{wadood2016brief}) due to the uncut portions between the cutouts serves as hard-stops when the notch beam's bending deflection meet the designed limitation ($\theta_0$). 
Assuming pure constant curvature bending underwent by each of the notch beams, the relationship between the notch's maximum bending angle and its corresponding maximum strain can be simplified as: 
\begin{equation}
    \theta_0=\frac{2h}{w}\cdot\epsilon_{max}
\end{equation}
where $h$ and $w$ are the height and width of the notch beam, respectively. Furthermore, $v$ is notch height for contacting, where $v=(h-(\frac{h}{\theta_0}-\frac{D_o}{2})\tan{\theta_0})$. 
Different from previous HRC designs with only patient-customized cannula body, the flexible tip of the new HRC is optimally designed to ensure distal manipulability without compromising its stiffness. The design parameters of the flexible tip are denoted as $\boldsymbol{x}_t=[h,w,t,\theta_0,N_{notch}]^\text{T}$, where $t$ is the offset distance between two adjacent notch beams and $N_{notch}$ is the total number of notches for bending in one DoF. From our experience and practice, the cannula tip length $L_t$, where $L_t=2N(h+t)$, should be $0.45$-$0.6$ times the lesion's maximum diameter denoted as $d_{c, \max}$ and the maximum bending angle of the flexible tip in the pre-curved plane should be larger than $135^{\circ}$ to guarantee a maximal coverage of the brain lesion. An optimization is formulated to solve the optimal notch parameters towards maximizing the notch beam's stiffness and the lesion coverage, satisfying several design constraints as follows:
\begin{equation}
 \label{optimization1}
 \begin{aligned}
& 	{\bf{x}}_{n,\text{best}}=\mathop{\arg\max}_{{\bf{x}}_n}(K_l+K_t+K_r)\\
&	\text{subject to}\left \{
		\begin{array}{l}
		0.4~\text{mm}\leq h \leq 0.9~\text{mm}\\
        0.28~\text{mm}\leq w \leq 0.5~\text{mm}\\
		1.35~\text{mm}\leq t \leq 2.0~\text{mm}\\
		4 \leq N \leq 14,~N \in \mathbb{N} ^{+}\\
        0.45 d_{c, \max}\leq L_t \leq 0.6 d_{c, \max}\\
        135^{\circ} \leq N\theta_0 \\
        \epsilon_{max} \leq 7\% \\
		\end{array} \right.	
  \end{aligned}
\end{equation}
 where $K_L = \frac{E(D_{o}-D_{i})w}{2h}$ is the longitudinal stiffness, { $K_t = \frac{E(D_{o}-D_{i})w^3}{8h^3+ 4.8\left(1+\mu\right)hw^2 }$ is the transverse stiffness}, $K_r = \frac{E(D_{o}-D_{i})w^3}{24h}$ is the rotational stiffness of the notch beam and $E$ and $\mu$ denote Young’s modulus and Poisson’s ratio, respectively.
 This optimization problem can be solved by many heuristic algorithms, for instance, Cuckoo Search (CS)~\cite{zeng2024model} and can be integrated into anatomy-specific design optimization frameworks~\cite{wang2022hybrid}.

To verify the improvements of the CAD-notch over the previously adopted rectangular notch, finite element analysis (FEA) simulations were performed. Firstly, the FEA simulations were applied to two single notches with same dimensions and parameters instead of the CAD feature ($w=0.30 mm$, $h=0.77 mm$, chamber diameter$=0.15 mm$ and $\theta_0=17^{\circ}$). $2.6 N$ cable pulling forces were first applied to bend both of the notches, leading to almost same bending angles (around $16^{\circ}$) and maximum strains (around $4.5\%$). Then, $5N$ cable forces were applied and the CAD notch was full deflected and closed with maximum strain of $6.38\%$. The maximum strain occurred in the rectangular notch was however $16.3\%$ which extremely exceeded the superelasicity range of the Nitinol material indicating the plastic deformation or broken of the notch beam. Next, the FEA simulations were performed to the whole notched tubes composed of the CAD notches and the rectangular notches. The rigid notch offset $t$ (See Fig.~\ref{cannula} (c)) and the total number of notches $N_{notch}$ were set to $1.43mm$ and $7$ for both the notched tubes. A cable with a diameter of $0.15mm$ was attached to the distal end of the notched tube and the cable was constrained to move in a plane that is either the notches' bending plane. The friction coefficient between the cable and the tube inner wall was set to 0.1. A $5N$ cable force was applied to the rectangular notched tube, leading to uneven bending from the proximal notch to the distal notch (See Fig.~\ref{fea} (e)) due to the cable friction~\cite{zeng2021modeling}. The largest deformed notch was the most proximal notch corresponding to a maximum strain of $12.4\%$ and the most distal notch only featured a $2.2\%$ maximum strain. Then, a larger cable force of $6N$ was applied to the CAD notched tube, generating a more appropriate bending configuration in which all the notches were fully bent and closed, forming a rigid body. It can be seen from Fig.~\ref{fea} (f) that all notches did not exceed the maximum strain limitation with a maximum strain occurred at the most distal notch beam of $6.2\%$. It is worthy to mention that all the CAD notches will be fully bent and close with a cable force of around $5N$ obtained from the same FEA setup.

However, we observed that the prototypes can not be bent to the maximum angle in its main deflection planes. The maximum bending angle is theoretically equal to $N\cdot\theta_0$. This is because the notch beams of the orthogonal notches and on the side closed to the bending circle center which are not supposed to have deformation, were deflected toward the opposite tube bending direction (See the inset photos in Fig.~\ref{fea} (f)).%
{The FEA simulation shown in Fig.~\ref{fea}(g) further revealed that the 'bending-back' phenomenon was mainly caused by the deformation of the non-actuated notch beams under large cable tension. This effect was amplified by the notch closure and the relatively large notch beam width-to-wall thickness ratio (0.3/0.1), resulting in a reduced maximum bending angle of the notched tube.}

To solve the {'bending back'} issue, we innovatively attach and rout the four  actuation cables in the planes which have a $45^{\circ}$ angle of the notch bending planes, retaining the CAD notch pattern design (Fig.~\ref{cannula} (c)). %
{While increasing the cable force for bending the notched tube, the 'bending-back' phenomenon is effectively eliminated. Consequently, the bending capability along the two primary actuation planes (i.e., the cable-routing planes) is substantially enhanced compared with the conventional $0^{\circ}$ routing configuration. This improvement results from the altered force transmission and cable-notch interaction introduced by the 45$^{\circ}$ cable-routing design.}
In addition, the bending stiffness of the CAD notched tube with $45^{\circ}$ cable routing angles has been improved without exceeding the maximum strain limitation of the material compared with the CAD notch tube with $0^{\circ}$ cable routing angles, as shown in Fig.~\ref{fea} (h) and (g). The detailed analysis and mechanics modeling of the $45^{\circ}$ cable routing notched tube are not in the scope of this research and is our future work.

In addition, wing-like cable fixtures shown in Fig.~\ref{cannula}(c) are inserted into slots within the uncut portion of the notched tube, robustly constraining the actuation cables in the two major bending planes.
The cable tip is soldered into a tubular fixture and firmly connected to the distal end of the notched tube through welding. A machined distal fixture is placed at the front of the four cable tips inside the notched tube, serving as the distal fixture for the central working channel and the FBG shape sensor. 

\subsection{Actuation system }
A compact actuation system has been developed to enable axial rotation and translation of the inner tube, along with omnidirectional bending of the flexible tip. The system consists of a cable-driven module and a pre-curved tube actuation module (Fig.\ref{cannula}), with the cable-driven module comprising a backend transmission (BKD) and motor pack (MPK). To ensure precise torque transmission from the MPK to BKD capstans, three spring-embedded coupler pairs maintain preload, minimizing slip and backlash while allowing rapid detachment. BKD stoppers secure the MPK to the adapter for quick BKD replacement with the HRC assembled, reducing setup time and supporting single-use workflows. The MPK houses three DC motors (DCX-12, Maxon Motor AG, Switzerland) and a custom PCB that consolidates wiring into two EMI-shielded cables (power and signal) for easy control-box connection; a linear stage, driven by a DCX-22 motor, handles HRC insertion and retraction. As shown in Fig.\ref{cannula}b-c, the BKD includes three capstan pairs and a pulley system on mounting elements: pairs C1 and C2 (each with Capstans B and F) actuate four antagonistic tendons for single-plane (1-DoF) tip bending; pair C3, a gear set, provides controlled HRC rotation for pre-insertion alignment and locks via screws to prevent pivoting. A cannula adapter—a machined stainless steel tube (OD 5 mm, ID 2.5 mm)—is clamped by the upper gear, interfacing the HRC to BKD and providing passages for instruments and the FBG sensor. The pulley system (four upper and eight middle pulleys) guides tendons smoothly to C1--C2, with optimized positions to minimize friction.

\section{Cannula shape sensing }
Robustly integrating a multi-core fiber Bragg grating (FBG) fiber into the HRC enables precise cannula shape sensing. In this section, a robust bending-free shape sensor with a $350~\mu m$ diameter was developed using a multi-core AGF fiber and a notched Nitinol sheath. Design, fabrication and integration of the shape sensor will be presented. And a proprioceptive HRC shape sensing solution will also be elaborated in this section, including the extended Kalman filter (EKF)-based FBG strain-curvature estimation, HRC shape reconstruction based on off-centered routed shape sensor and sequential calibration procedures designed for CSRs with an initial curved shape.


 

\subsection{Shape sensor fabrication and integration to the HRC}

\begin{figure}[htbp]
    \centering
 \includegraphics[width=\columnwidth]{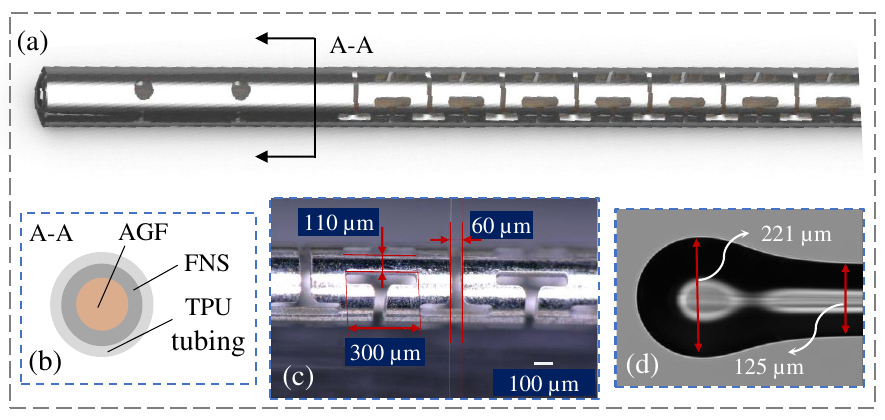}
\caption{(a) Diagram of the multi-core FBG shape sensor. (b) Cross-section of the sensor. (c) SEM photo of the FNS sample. (d) Ball-lens fabricated at the AGF tip.}
    \label{fbg}
\end{figure}



The multi-core AGF sensor and an optical frequency domain reflectometry (OFDR) interrogator were used in this work owing to their higher spatial resolution for flexible shape sensing compared to regular FBG fibers interrogated by wavelength-division multiplexing (WDM) techniques~\cite{al2020improved}.
The shape sensor consists of an AGF with a diameter of 0.19~mm, a notched Nitinol sheath (referred to as FNS) with an OD of 0.35~mm and the wall thickness of 0.05~mm, and an outermost soft tubing made of thermoplastic polyurethane (TPU) serving as a shape sensing channel, as shown in Fig.\ref{fbg} (a) and (b). The FNS is used to eliminate the twist of the optical fiber when the HRC is bending and enhance the elastic support of the optical fiber.   
As shown in Fig.~\ref{fbg} (c) which is an SEM photo of the FNS, symmetrically T-shaped notch patterns were cut along a tiny Nitinol tube, equally and alternately distributed in two orthogonal planes. Specific notch parameters (i.e. the width and height of the notch beam and and the notch offset) were carefully selected (with values shown in Fig.~\ref{fbg} (c)) based on FEA to balance the bending rigidity and maximum bending curvature of the FNS. The notch number $N$ was set to 200 to match the required sensing length of the AGF. The T-shaped notch pattern offers isotropic bending stiffness to the FNS, preventing excessive compression or stretch of the AGF. 
The notches in the FNS will lock itself and become rigid when bent to its maximum designed curvature. 
In terms of the fabrication of the FNS, a femtosecond laser cutter with off-axis cutting capability (StarCut Tube, Coherent, Germany) was used to engrave the notches along a Nitinol tubing, forming the FNS. Femtosecond laser can engrave the Nitinol tube with ultra-high cutting surface quality and  minimize the heat effect on the material and its off-axis cutting capability can ensure the width of the notch beam being constant from the outer to the inner surfaces of the tube. 

During the development of the AGF shape sensor, we observed significant increase of sensing noise when the AGF tip was contaminated or contacted other media. This is because the back-reflections are induced at the AGF tip that features an originally flat-cutting surface, leading to the reflected lights become noises for the grating wavelength changes sensing. In addition, the wear of the fiber tip can result in an increase in unexpected distorted reflections (i.e., sensor drifts~\cite{deaton2023towards}) as the use time increases. 
Therefore, we proposed to fabricate a ball-lens at the AGF tip, as shown in Fig.~\ref{fbg}(d), to improve the stability and sensing accuracy for in-situ AGF shape sensing by eliminating the tip back-reflection and increasing the SNR. 
{The spherical surface changes the optical reflection condition from a normal flat interface reflection to a distributed curved-surface reflection, reducing coherent back-reflection into the sensing core and improving signal-to-noise ratio.}
The ball-lens is fabricated through four steps: 1) Strip the AGF tip with a length of around 80~mm, 2) Cut the stripped AGF tip using a fiber cleaver (LDC401, Thorlabs, US), 3) Make the ball-lens using a fiber splicer (Vytran, Thorlabs, US) and 4) Recoat the AGF tip using DeSolite coating material (AB950200, Thorlabs, US) implemented by an optical fiber recoater (PTR305, Thorlabs, US).
It should be noted that the AGF used in this work is a multi-mode optical fiber with a $125~\mu m$ cladding. 

After making the ball-lens at the AGF tip, the AGF was inserted into the FNS, and the distal half of the ball-lens was placed outside the FNS tip. Bio-compatible epoxy resin adhesive (E-83S, Alders, China) was applied to the proximal ends of the FNS and the AGF. 
When the epoxy was fully cured, an elastic and shielded AGF-shape-sensor was formed. Then, the AGF-shape-sensor was inserted into the TPU tubing that was well routed in the HRC. Then the FNS tip (distal straight portion, see Fig.~\ref{fbg}(a)) was bonded with the HRC tip fixture. Plasticine was used in our work to bond the shape sensor and the HRC tip for easy separation and convenience in the lab. However, for real neurosurgical procedures, bio-compatible and detachable glue should be used to robustly bond the shape sensor tip and the HRC tip.


\subsection{Shape sensing algorithm}

\subsubsection{FBG Strain-Curvature relationship}

When setting the spatial resolution of the AGF ($\Delta s$) for OFDR interrogation, the AGF will possess $N$ FBG-sets with uniform curve length of $\Delta s$ and a sum of $N+1$ FBG-nodes, $P_f^{0:N}$, attached to the two ends of each FBG-set. The OFDR interrogating system used in this work (RTS125+, Sensuron, US) could simultaneously decode the strain of every grating with a sampling frequency of up to 100 Hz, we thus established the AGF shape sensing model starting from the FBG strain-curvature relationship.
According to Kirchhoff rod theory, assuming the fiber is under the purely bending condition without twist, the axial strains induced by the bending motion for each FBG-set can be represented as:

{\fontsize{7}{11}\selectfont
\begin{equation}
\begin{aligned}
\underbrace{\left[\begin{array}{c}
\varepsilon_{1}(s) \\
\varepsilon_{2}(s)\\
\varepsilon_{3}(s)
\end{array}\right]}_{{\boldsymbol{z}}(s)}= & 
{\underbrace{\left[\begin{array}{ccc}
-r_{1} \sin \left(0\right) & r_{1} \cos \left(0\right) & 1 \\
-r_{2} \sin \left(\theta_{12}\right) & r_{2} \cos\left(\theta_{12}\right) & 1  \\
-r_{3} \sin \left(\theta_{12}+\theta_{23}\right) & r_{3} \cos\left(\theta_{12}+\theta_{23}\right) & 1 
\end{array}\right]}_{\boldsymbol{M}}}
\underbrace{\left[\begin{array}{c}
\kappa(s) \cos \phi(s) \\
\kappa(s) \sin \phi(s) \\
\varepsilon_{0}(s)
\end{array}\right]}_{\boldsymbol{h}(s)}
\end{aligned}
\label{fbg_strain_equation}
\end{equation}}

where $s\in [0, N\Delta s]$ is the arc coordinate along the AGF from the its sensing base to its distal end; $\kappa (s)$ and $\phi(s)$ are the curvature and the angular offset from the neutral bending plane to the curvature vector at the curve position $s$, respectively; $r_i$ is the center distance between the $i^{\text{th}}$ core to the center core; and $\theta_{12}$, $\theta_{23}$ and $\theta_{31}$ are all equal to $120^{\circ}$ (See Fig.~\ref{fbg model}(a)).  The local coordinate of each FBG-set, $\{ F_g^i\}$, is defined at the FBG-set's distal end and its origin coincides with the $(i)^{\text{th}}$ FBG-node). Its $z-axis$ is always tangent to the AGF center line and $x-axis$ is pointing to the $1^{\text{st}}$ core (See Fig.~\ref{fbg model}(a) and (b)). $\varepsilon_{0}$ is the strain bias due to additional axial strain and temperature change.

Conventionally, by solving $\boldsymbol{h}(s)=\boldsymbol{M}^{-1} \boldsymbol{z}(s)$, $\kappa(s)$ and $\phi(s)$ can be calculated as:
\begin{equation}
    \kappa(s)=\sqrt{x_{1}(s)^{2}+x_{2}(s)^{2}}
    \label{fbg_kappa}
\end{equation}
\begin{equation}
    \phi(s)=\operatorname{atan2}\left(x_{2}(s),  x_{1}(s)\right) .
    \label{fbg_phi}
\end{equation}

However, the wavelength signals measured by the OFDR interrogator usually contain more noise and have a low SNR due to the extremely weak reflectivity ($<0.1\%$) of the gratings and environmental interferences. Hence, an EKF-based estimator was implemented to estimate the curvature and strain bias of each FBG-set.    

\subsubsection{Extended Kalman filter-based curvature estimator formulation }
Define the state vector at time instant $t$ for an FBG-triplet as:
\begin{equation}
\mathbf{x}_t=\left[\begin{array}{lll}
\kappa & \phi & \varepsilon_{0}
\end{array}\right]^{\boldsymbol{\top}}_t~\in \mathbb{R}^{3}
\end{equation}
the state transition model can be formulated as:
\begin{equation}
\mathbf{x}_{t+1}=\mathbf{A} \mathbf{x}_t+\mathbf{w}_t
\end{equation}
where $\mathbf{A}$ refers to the state transition which is an $3 \times 3$ identity matrix ($\mathbf{I}_3$) and $\mathbf{w}_t\in \mathbb{R}^{3}$ is the process noise with covariance $\mathbf{Q} \in \mathbb{R}^{3 \times 3}$ which is zero-mean multivariate Gaussian noise.
 
Then, by defining $\mathbf{z}_t \in \mathbb{R}^3$ in  \eqref{fbg_strain_equation} as the measurement vector, 
the observation model is formulated as
\begin{equation}
\mathbf{z}_t=\mathbf{f}\left(\mathbf{x}_t\right)+\mathbf{v}_t  
\label{observation model} 
\end{equation}
where $\mathbf{v}_t\sim\mathcal{N}(0, \mathbf{R}) \in \mathbb{R}^3$ is also the zero-mean multivariate Gaussian noise with covariance $\mathbf{R} \in \mathbb{R}^{3 \times 3}$ which is the observation noise. 
According to \eqref{fbg_strain_equation}, the linearization $\mathbf{F}_t$ of the observation model \eqref{observation model} is: 
\begin{equation}
 \mathbf{F}_t=\boldsymbol{M}\frac{\partial \boldsymbol{h}}{\partial \boldsymbol{x}}|_{\widehat{\boldsymbol{x}}_{t \mid t-1}}
\in \mathbb{R}^{3\times3}
\end{equation}
Define the predicted state and covariance estimations as:
\begin{equation}
\begin{aligned}
& \widehat{\mathbf{x}}_{t \mid t-1}=\mathbf{A} \widehat{\mathbf{x}}_{t-1 \mid t-1} \\
& \mathbf{P}_{t \mid t-1}=\mathbf{A} \mathbf{P}_{t-1 \mid t-1} \mathbf{A}^{\top}+\mathbf{Q}
\end{aligned}
\end{equation}
and calculate the Kalman gain $\boldsymbol{K}_t \in \mathbb{R}^{3 \times 3}$ via 
\begin{equation}
\boldsymbol{K}_t=\boldsymbol{P}_{t \mid t-1} \mathbf{F}_t^{\boldsymbol{\top}}\left(\mathbf{F}_t \boldsymbol{P}_{t \mid t-1} \mathbf{F}_t^{\boldsymbol{\top}}+\boldsymbol{V}\right)^{-1}
\end{equation}
the updated state estimate $\widehat{\mathbf{x}}_{t \mid t}$ and the updated covariance estimate $\mathbf{P}_{t \mid t}$ is obtained as:
\begin{equation}
\label{ekf}
\begin{aligned}
& \widehat{\mathbf{x}}_{t \mid t}=\widehat{\mathbf{x}}_{t \mid t-1}+\mathbf{K}_t\left(\mathbf{z}_t-f\left(\widehat{\mathbf{x}}_{t \mid t-1}\right)\right) \\
& \mathbf{P}_{t \mid t}=\left(\mathbf{I}_{3}-\mathbf{K}_t \mathbf{F}_t\right) \mathbf{P}_{t \mid t-1}
\end{aligned}
\end{equation}

A total of $N$ EKF-based estimators are simultaneously running for estimating $\kappa$ and $\phi$, of a total of $N$ FBG-sets along the AGF sensing length.  

\subsubsection{AGF shape reconstruction}
\begin{figure}[htbp]
    \centering
    \includegraphics[width=\columnwidth]{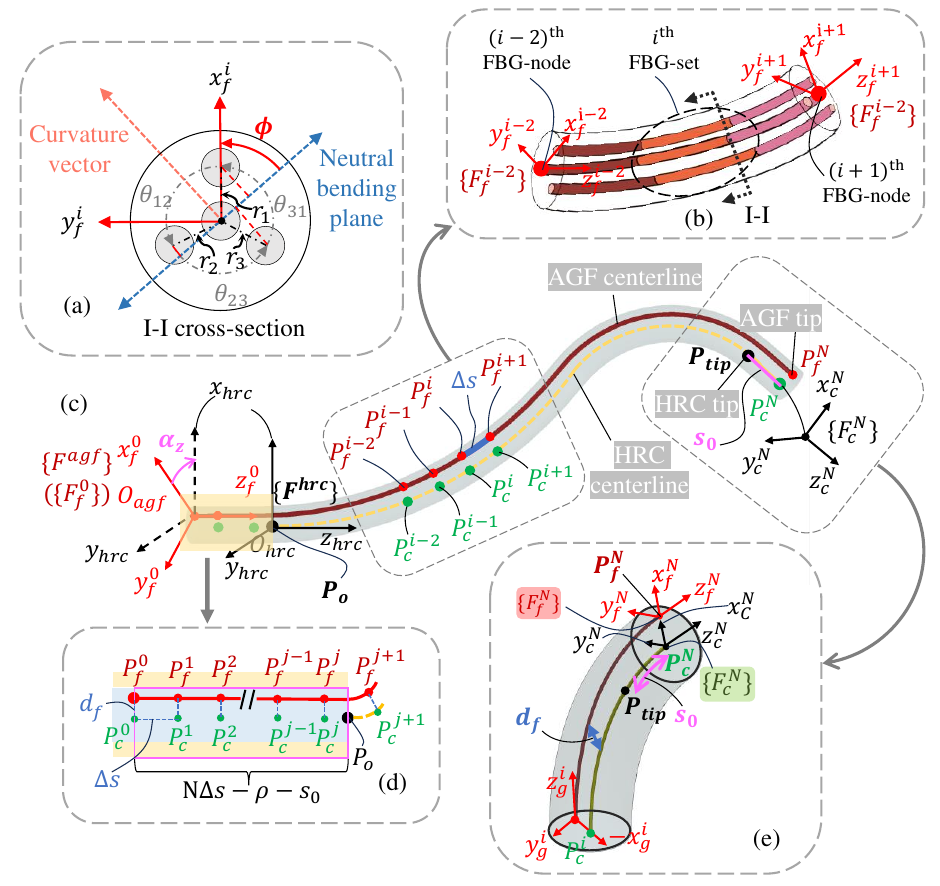}
    \caption{Schematic diagrams for the HRC shape sensing using the AGF shape sensor: (a) The configuration parameters of the $i^{\text{th}}$ FBG-set expressed in its local frame when the the FBG-set is under a bending condition; (b) Graphic of three adjacent FBG-sets showing the definitions of FBG-nodes and local frames; (c) Core frames amd nodes definitions for AGF and HRC shape reconstruction; (d) Diagram of the geometric relationships between 1) the FBG-nodes and HRC-nodes and 2) frame $\{F^{agf}\}$ and frame $\{F^{hrc}\}$, corresponding to the insertion distance, $\rho$; (e) Illustration of the geometric relationships between the frames $F^{tip}$, $\{F_f^{N}\}$ and $\{F_f^{i}\}$, and the position of the HRC tip and $i^{\text{th}}$ HRC-node, for HRC shape reconstruction and tip recognition.}
    \label{fbg model}
\end{figure}

To reconstruct the AGF shape with a higher computational efficiency, the transformation matrices method~\cite{paloschi20203d} is adopted in our shape reconstruction algorithm. As recalled, the proximal and distal ends of each FBG-set are defined as FBG-nodes. For example, The $(i-1)^{th}$ FBG-node and $i^{th}$ FBG-node are the proximal and distal ends of the $i^{th}$ FBG-set, respectively (see Fig.~\ref{fbg model}(b)). These FBG-nodes are defined as $P^{i}_{f}$, where $i\in [0, 1, 2, \ldots, N]$. 
The AGF base frame, $\{F^{agf}\}$, is defined at the proximal end of the $1^{st}$ FBG-set and its origin coincides with the $0^{th}$ FBG-node. Its $z-axis$ is always tangent to the AGF centerline and pointing to the distal direction and its $x-axis$ is pointing to the $1^{st}$ Core (see Fig.~\ref{fbg model}(c)). 
Assuming all the FBG-sets undergo purely constant curvature bending,
the homogeneous transformation for the $i^{th}$ FBG-triplet between $\{F^{i-1}_{f}\}$ and $\{F^{i}_{f}\}$ can be derived as:
\begin{equation}
    ^{i-1}_{i}\boldsymbol{T}_{f}=\left[\begin{array}{cc}
^{i-1}_{i}\boldsymbol{R}_{f}& ^{i-1}\boldsymbol{P}^{i}_{f} \\
\boldsymbol{0}_{1\times3} & 1\\
\end{array}\right]
\label{FBG_HTM_local}    
\end{equation}
where 
\begin{equation}
\begin{aligned}
&  ^{i-1}_{i}\boldsymbol{R}_{f}=
	\begin{bmatrix}
		\begin{smallmatrix}
   \cos{\phi^{i}} & \sin{\phi^{i}} & 0 \\
   -\sin{\phi^{i}} & \cos{\phi^{i}} & 0\\
   	0 & 0 & 1
		\end{smallmatrix}
	\end{bmatrix}
	\begin{bmatrix}
		\begin{smallmatrix}
   \cos{\theta^{i}} & 0 & -\sin{\theta^{i}} \\
      	0 & 1 & 0\\
 \sin{\theta^{i}} & 0 & \cos{\theta^{i}} 
		\end{smallmatrix}
	\end{bmatrix}
 	\begin{bmatrix}
		\begin{smallmatrix}
   \cos{\phi^{i}} & -\sin{\phi^{i}} & 0 \\
 \sin{\phi^{i}} & \cos{\phi^{i}} & 0\\
   	0 & 0 & 1
		\end{smallmatrix}
	\end{bmatrix}\\
&  ^{i-1}_{}\boldsymbol{P}^{i}_{f}=\begin{bmatrix}
		\begin{smallmatrix}
   \cos{\phi^{i}} & \sin{\phi^{i}} & 0 \\
   -\sin{\phi^{i}} & \cos{\phi^{i}} & 0\\
   	0 & 0 & 1
		\end{smallmatrix}
	\end{bmatrix}
	\begin{bmatrix}
		\begin{smallmatrix}
   \frac{1}{\kappa^{i}} (1-\cos{\theta^{i}}) & 0 &   \frac{1}{\kappa^{i}} \sin{\theta^{i}}
		\end{smallmatrix}
	\end{bmatrix}^{\boldsymbol{\top}}\\
\end{aligned}
\label{FBG_HTM_local_2}  
\end{equation}
Then, the homogeneous transformation (HTM) from $\{F^{i}_{f}\}$ to the base frame $\{F^{agf}\}$ can be calculated as:
\begin{equation}
     ^{agf}_{i}\boldsymbol{T}_{f}=\prod_{i=1}^{N}{^{i-1}_{i}\boldsymbol{T}_{f}}=\left[\begin{array}{cc}
^{agf}_{i}\boldsymbol{R}_{f} & ^{agf}\boldsymbol{P}_{f}^i \\
\boldsymbol{0}_{1\times3} & 1\\
\end{array}\right]
\label{FBG_htm_total}
\end{equation}
where $^{agf}_{i}\boldsymbol{R}_f=\prod_{i=1}^{N}{^{i-1}_{i}\boldsymbol{R}_{f}}$ and $^{agf}\boldsymbol{P}^{i}_{f}$ are the orientation and position of $i^{th}$ FBG-node in the AGF's base frame $\{F^{agf}\}$. Consequently, given the $\kappa$ and $\phi$
for every FBG-triplet and calculating \eqref{FBG_htm_total} iteratively, the AGF centerline shape can be reconstructed in the AGF's base frame, represented by the position and orientation of every discrete FBG-node. 

\subsection{HRC shape reconstruction}
The HRC shape, $\Lambda$, is referred to the continuous centerline of the extended out portion of the steerable inner tube between the origin of the global frame and the HRC tip position (refer to the yellow curve in Fig.~\ref{fbg model}(c)). 
As depicted in Fig.~\ref{fbg model}(c), the global frame of the HRC, $\{F^{hrc}\}$, is defined at the distal end of the outer tube ($\{P_o\}$), with the Z-axis tangent to the HRC centreline and pointing towards the distal end and the X-axis pointing to the center of the circle of the pre-curved segment. The HRC tip position is the distal end of the most distal notch beam of the flexible cannula tip, known as $P_{tip}$.

Before performing the HRC shape reconstruction, each FBG-set's local frame should first be rotated with an angle of $\alpha_z$ around its own Z-axis to align the AGF's base frame being parallel to the HRC global frame, such that the neutral bending planes of the AGF shape sensor and the HRC are coincident. Then, \eqref{FBG_htm_total} becomes 
\begin{equation}
\label{AGF_rotation_alpha_z}
    ^{agf}_{i+1}\boldsymbol{T}_{f}=T_{\alpha_{z}}\prod_{i=1}^{N-1}{^{i}_{i+1}\boldsymbol{T}_{f}},\quad T_{\alpha_{z}}=
    \begin{bmatrix}
		\begin{smallmatrix}
   \cos{\alpha_{z}} & \sin{\alpha_{z}} & 0 & 0 \\
   -\sin{\alpha_{z}} & \cos{\alpha_{z}} & 0 & 0\\
   	0 & 0 & 1 &0 \\
    0 & 0 & 0 & 1 
		\end{smallmatrix}
	\end{bmatrix}
\end{equation}

Corresponding to the $(N+1)$ FBG-nodes, there are $(N+1)$ HRC-nodes ($P_c^{0:N}$) defined along the centerline of the steerable inner tube with the same spatial spacing as the FBG-nodes ($\Delta s$). The coordinates of the $i^{\text{th}}$ HRC-node expressed in the corresponding AGF local frame $\{F^{i}_f\}$ is $[-d_f, 0, 0]^{\boldsymbol{\top}}$, enabling expressing these HRC-nodes in the AGF's base frame by the following calculation:
\begin{equation}
    \begin{bmatrix}
    ^{agf}{\boldsymbol{P}}{_c^i} \\
   1\\
	\end{bmatrix} =  ^{agf}_{i}\boldsymbol{T}_f \cdot
    \begin{bmatrix}
    -d_f & 0 & 0 & 1
    \end{bmatrix}^{\boldsymbol{\top}}
\end{equation}

Due to the fact that the AGF is off-centered routed within the HRC inner tube and fixed with the HRC only at their distal ends, the relative distance from the AGF base to the HRC's global frame is not constant when the HRC is actuated, and the arc length of the HRC shape is also variating as the insertion/retraction motion happens, as shown in Fig~\ref{fbg model}(d). However, the instantaneous HRC shape arc length is available with knowledge of the current insertion length ($\rho$) and the fixed assembly offset between the AGF tip and the HRC tip ($s_0$), which can be identified through off-line calibrations. Hence, the instantaneous curve length from the $N^{\text{th}}$ HRC-node ($P_c^{N}$) to the global frame $\{F^{hrc}\}$ can be calculated as $\rho^{*}=\rho+s_0$, enabling a feasible HRC shape reconstruction in the local frame $\{F_c^{N}\}$, as shown in Fig~\ref{fbg model}(c) and (e).

Representing the pose of the corresponding nodes along the HRC central line in the frame $\{F^{agf}\}$, we have
\begin{equation}
^{agf}_{c-N}\boldsymbol{T}=^{agf}_{N}\boldsymbol{T}_{f}\cdot
\begin{bmatrix}
    \textbf{I}_{3} & 
    \begin{bmatrix}
    -d_f & 0 & 0
    \end{bmatrix}^{\boldsymbol{\top}}\\
   \textbf{0}_{1\times3} &1\\
	\end{bmatrix}=
 \begin{bmatrix}
    ^{agf}_{c-N}\boldsymbol{R} & ^{agf}\boldsymbol{P}_c^N\\
    \textbf{0}_{1\times3} & 1
    \end{bmatrix}
\end{equation}
the position of all the HRC-nodes $P_c^i$ where $i\in [0, 1, 2, \cdots, N]$ can be expressed in the frame $\{F^{N}_c\}$ as:
\begin{equation}
    \begin{bmatrix}
  ^{c-N}{\boldsymbol{P}}{_c^i}\\
   1\\
	\end{bmatrix} =
    ^{agf}_{c-N}\boldsymbol{T}^{-1}\cdot 
    \begin{bmatrix}
     ^{agf}{\boldsymbol{P}}{_c^{i}}\\ 
    1
    \end{bmatrix}
\end{equation}
With these knowledge of $^{c-N}{\boldsymbol{P}}{_c^{0:N}}$, $\rho^{*}$ and $\Delta s$, the position of the global frame $P_o$ can be found in the frame of $\{F^{N}_c\}$ via cubic spline interpolation (CSI)~\cite{mckinley1998cubic}:
\begin{equation}
    ^{c-N}P_o=\textit{CSI}(^{c-N}{\boldsymbol{P}}_c^{0:N},\quad \Delta s,\quad \rho^*)
\label{csi_hrc_base}
\end{equation}
Similarly, with these knowledge of $s_0$, the HRC tip position can be found as:
\begin{equation}
    ^{c-N}P_{tip}=\textit{CSI}(^{c-N}{\boldsymbol{P}}_c^{0:N},\quad \Delta s,\quad s_0)
\label{csi_hrc_tip}
\end{equation}
And given the curve length, $s\in [s_0,\rho^*]$, from the origin of the frame $\{F^{N}_c\}$ to any point along the HRC shape, the corresponding position expressed in the frame $\{F^{N}_c\}$ can be obtained via:
\begin{equation}
    ^{c-N}P_{\Gamma(s)}=\textit{CSI}(^{c-N}{\boldsymbol{P}}_c^{0:N},\quad \Delta s,\quad s)
\label{csi_hrc_point}
\end{equation}
As the HRC global $\{F^{hrc}\}$ has the same orientation as the AGF base frame $\{F^{agf}\}$, the HTM from $\{F^{hrc}\}$ to $\{F^{N}_c\}$ can be constructed as:
\begin{equation}
   ^{hrc}_{c-N}\boldsymbol{T}= ^{c-N}_{hrc}\boldsymbol{T}^{-1}=\left[\begin{array}{cc}
^{agf}_{N}\boldsymbol{R}_f^{\boldsymbol{\top}} & ^{c-N}\boldsymbol{P}_o\\
\textbf{0}_{1\times3} & 1\\
\end{array}\right]^{-1}
\end{equation}
Then, the HRC shape ($\Gamma(s)$)  
can be expressed in the global frame $\{F^{hrc}\}$ by performing the following homogeneous transformation:
\begin{equation}
    \begin{bmatrix}
   ^{hrc}P_{\Gamma(s)} \\
   1\\
	\end{bmatrix} = ^{hrc}_{c-N}\boldsymbol{T}\cdot\begin{bmatrix}
   ^{c-N}P_{\Gamma(s)}\\
   1\\
	\end{bmatrix}, \quad\text{where}\quad s\in 
\left[\begin{array}{cc}
s_0, & \rho^* \\
\end{array}\right].
\label{global_hrc_shape}
\end{equation}
It should be noted that when $s=\rho^*$, $^{hrc}P_{\Gamma(\rho^*)}$ is directly set to $[0,0,0]^{\boldsymbol\top}$, despite the fact that the values close to zero  will be calculated according to \eqref{global_hrc_shape}.

\subsection{Sequential calibration procedures}
\begin{figure}[h!]
    \centering
    \includegraphics[width=0.95\columnwidth]{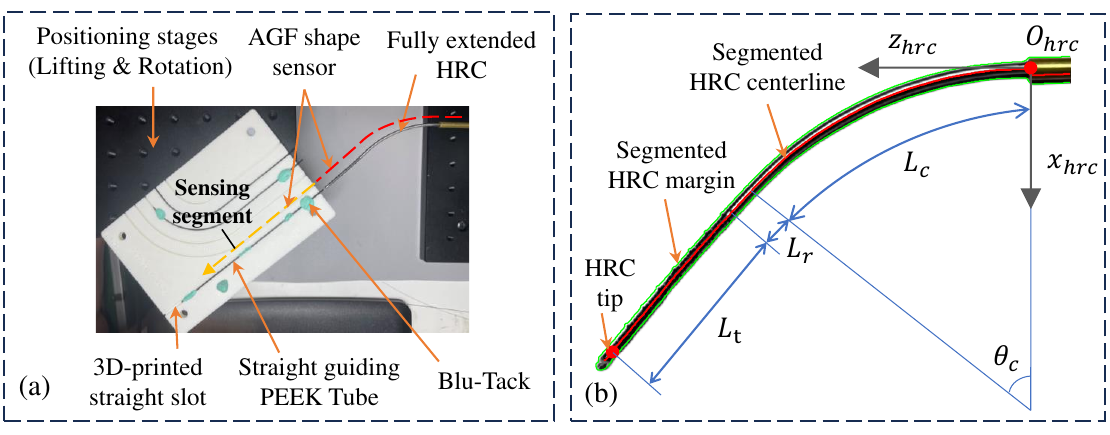}
    \caption{Images regarding the HRC shape sensing calibration procedures showing: (a) Setup for calibration step-1 and (b) The segmentation and extraction of the fully extended HRC outer margin and centerline for calibration step-4.}
    \label{fbg_calibration}
\end{figure}

To ensure the accurate HRC shape sensing, four sequential calibration procedures (CPs) were carried out as follows:
\subsubsection{CP-1: AGF zero-strain calibration}
The steerable inner tube was firstly fully extended out of the outer tube and the shape sensor was then pushed into the shape-sensing channel with the distal sensing segment fully outside the HRC tip (An additional 10~mm extended out of the HRC tip was preferred to guarantee that no curvature showed at the proximal end of the sensing segment). The extended segment of the shape sensor was then inserted into a low-friction PEEK tube (with an ID of 0.7 mm) lying in a perfectly straight slot in a 3D-printed template, as shown in Fig.~\ref{fbg_calibration}(a). A manually-operated positioning system including a lifting stage and a rotational state was used to warrant no significant interaction between the shape sensor and the PEEK tube during the insertion process.
After the insertion process, the AGF was supposed to go through a zero-strain condition for all the FBG-sets. The Bragg wavelength for each FBG sensor at zero-strain condition was recorded by the FBG interrogating software for the following strain sensing. 

\subsubsection{CP-2: Angular offset identification between the AGF and the HRC}
After completing the zero-strain calibration, the shape sensor was fully retracted into the shape-sensing channel inside the HRC. The shape sensor tip was then bonded with the HRC tip as aforementioned in Section-3.1. 
The angular offset ($\alpha_Z$) between the AGF and the HRC should be identified to align the AGF local frame with the HRC global frame. Since the HRC featured a planer configuration under this configuration, the y-coordinates of the HRC centerline should equal be to zero. To simplify the computation and not lose generality, \eqref{AGF_rotation_alpha_z} was used to solve the $\alpha_Z$ via the following optimization:
\begin{equation}
\begin{aligned}
& \alpha_z=\argmin \sum_{i=1}^{N} \left\| 
\begin{bmatrix}
\begin{smallmatrix}
    0&1&0&0
\end{smallmatrix}
\end{bmatrix}
^{agf}_i{\boldsymbol{T}}{_f}
\begin{bmatrix}
\begin{smallmatrix}
    0&0&0&1
\end{smallmatrix}    
\end{bmatrix} 
\right\|\\
& \text{s.t.}\quad -\pi \leq \alpha_z \leq \pi
\end{aligned}
\label{alpha_z_calculation}
\end{equation} 

\subsubsection{CP-3: Initial AGF twist calibration}
The manufacturing and assembling processes can cause a twist along the AGF, which results in a helically twisted positioning of the fiber cores. During the AGF shape sensing, this twist cannot be discriminated from experimentally measured twist. Hence, after obtaining $\alpha_z$ in \textit{CP-2}, by defining the initial curvature angle for $i^{th}$ FBG-triplet as $\phi_{t0}^{i}$, the initial curvature angle for each FBG-triplet can be calculated via:
\begin{equation}
\label{twist angle calibration}
\begin{aligned}
&
\begin{bmatrix}
    \begin{smallmatrix}
       \phi_{t0}^1 & \ldots & \phi_{t0}^i & \ldots & \phi_{t0}^N
    \end{smallmatrix}
\end{bmatrix}^{\boldsymbol{\top}}
 =\argmin \sum_{i=1}^{N} \left\| 
\begin{bmatrix}
\begin{smallmatrix}
    0&1&0&0
\end{smallmatrix}
\end{bmatrix}
^{agf}_i{\boldsymbol{T}}{_f}
\begin{bmatrix}
\begin{smallmatrix}
    0&0&0&1
\end{smallmatrix}    
\end{bmatrix} 
\right\|\\
& \text{s.t.}\quad
\left\{
\begin{array}{l}
 \text{$\alpha_z$ from \eqref{alpha_z_calculation}}\\
 \phi^i\text{~inputted in \eqref{FBG_HTM_local_2}}: \phi^i=\phi^i-\phi_{t0}^i\\
     -\pi \leq \phi_{t0}^i \leq \pi\text{,~where~} i\in 
\begin{bmatrix}
    \begin{smallmatrix}
        1 & \ldots & N
    \end{smallmatrix}
\end{bmatrix}  \\   
\end{array} 
\right.
\end{aligned}
\end{equation} 
Afterwards, the $\phi^i$ inputted into \eqref{FBG_HTM_local}\eqref{FBG_HTM_local_2}\eqref{FBG_htm_total} became $\phi_{new}^i=\phi_{}^i-\phi_{t0}^i$ where $\phi_{}^i$ was estimated by \eqref{ekf}.

\subsubsection{CP-4: AGF-HRC tip inital offset identification}
During the manufacturing process of the AGF, the relative position between the most distal grating and the fiber tip can not be strictly guaranteed, and the relative distance between the AGF tip and the HRC tip is also difficult to control during the assembling process. As a result, $s_0$, the curve length between the $N^{\text{th}}$ HRC-node and the HRC tip position $P_{tip}$, should be calibrated to ensure accurate HRC shape reconstruction and tip position measurement. As shown in Fig.~\ref{fbg_calibration}(b), based on a photo taken on the top of the HRC after the CP-3, the HRC shape w.r.t the fully extended HRC configuration was extracted by segmenting the HRC outer margin using CV2. Then, the HRC base ($\boldsymbol{P}_o^*$) and tip position ($\boldsymbol{P}_{tip}^*$) were manually selected in the extracted HRC shape ($\Gamma^*$). The extracted HRC shape was discretized with uniform spatial curve spacing of $\frac{L_c+L_r+L_t}{50}$ mm and their coordinates in the HRC global frame can be recorded as $^{hrc}\boldsymbol{P}_c^{*}(s^*)$, where $s^*\in [0, L_c+L_r+L_t]$. Then, the AGF-HRC tip initial offset can be calibrated by solving the following optimization problem:
\begin{equation}
\begin{aligned}
& s_{0}=\argmin\quad\sum \left\| 
^{hrc}\boldsymbol{P}_c^{*}(s^*)-^{hrc}\boldsymbol{P}_c(s^*)
\right\|\\
& \text{s.t.}\quad
\left\{
\begin{array}{l}
 \text{$\alpha_z$ from \eqref{alpha_z_calculation}}\\
 \begin{bmatrix}
    \begin{smallmatrix}
 \phi_{t0}^1 & \ldots & \phi_{t0}^i & \ldots & \phi_{t0}^N
    \end{smallmatrix}
\end{bmatrix}^{\boldsymbol{\top}} \text{from}\quad \eqref{twist angle calibration}\\ 
0 \leq s_0 \leq 5
\end{array} 
\right.
\end{aligned}
\label{tip_calculation}
\end{equation} 
where $s^*\in [0, \frac{L_c+L_r+L_t}{50}, 2\frac{L_c+L_r+L_t}{50}, \cdots, L_c+L_r+L_t]$ and $^{hrc}\boldsymbol{P}_c(s^*)$ are the corresponding positions expressed in the global frame calculated via the whole HRC shape sensing algorithm substituting a guess value of $s_0$ from the optimization solver. The upper and lower boundaries of $s_0$ in \eqref{tip_calculation} is defined empirically according to the shape sensor assembling process.  

In addition, the \textit{interior-point} optimization algorithm~\cite{byrd1999interior} was used for solving the optimization problems in \textit{CP-2} and \textit{CP-3}, and the \textit{trust-region reflective} optimization algorithm~\cite{byrd2000trust} was employed for solving the optimization problem in \textit{CP-4}. Both optimization algorithms are supported by the \textit{fmincon} function in MATLAB (2020b, The Mathworks Inc., US).

\section{Motion Control}
\label{control section}
\subsection{Task-dependent HRC motion control framework}
Towards precisely accomplishing neurosurgical procedures using the HRC, three key requirements should be fulfilled regarding its motion control as following:
\begin{enumerate}
    \item To minimize the trauma to the healthy brain tissue when inserting/retracting the HRC approaching/leaving the brain lesion, the control framework should be able to navigate the HRC following a fixed trajectory (planer or spatial) via FTL motion during the insertion and retraction process under the HRC shape feedback.
    \item To perform dexterous and precise distal manipulation inside the brain lesion, the control framework should be able to steer the HRC tip to follow different trajectories in the HRC's entire operational space under the HRC tip position feedback.
    \item To ensure that the surgeon can efficiently hand-over the HRC motion control in response to any emergencies during the surgery, the system must be able to be operated directly and remotely by the surgeon without relying on any postural feedback.   
\end{enumerate}


In our previous work~\cite{yan2022continuum}, a HRC task-dependent motion control framework for ICH aspiration using the real-time tip position feedback was proposed. It is capable of navigating the entire HRC to follow a planer C-shaped curve trajectory but requires the pre-operative configuration-space motion planning driven by the kinematics model of the HRC. And it is also capable of implementing independent distal manipulation based on an optimal controller with a data-driven online Jacobian estimation method without any prior knowledge of the robot models, which achieved sub-millimeter distal tracking accuracy. This independent distal manipulation control strategy with only the two tip bending-DoFs being active and the translational-DoF being frozen is valid for ICH aspiration, because the HRC can aspirate the peripheral hemorrhage layer by layer with planer circular tip trajectories, aligning the ICH's long axis with the HRC centerline. It is however difficult to implement for other neurosurgical procedures which require the HRC to follow  spatial trajectories and non-circular planer trajectory in its operational space. Furthermore, the optimization-based online Jacobian estimation is failed to estimate the overall Jacobian matrix of the HRC but only the 2-DoF flexible tip due to the complicated motion coupling introduced by the pre-curved segment.

To achieve the aforementioned requirements 1 and 2, a new task-dependent HRC motion control framework was established in this work leveraging the real-time HRC shape and tip position feedbacks from the AGF shape sensor. 
The new task-dependent control framework (TDCF) is based on a novel variable-length shape controller (VLSC) for the HRC navigation and a hybrid tip position controller (HTPC) for its distal manipulation based on a piecewise constant curvature (PCC)-based kinematics model~\cite{yan2022continuum} and a learning-based motion compensator~\cite{wang2023learning}. The VLSC can navigate the HRC to autonomously follow a non-linear trajectory by FTL motion relying on the real-time HRC shape feedback, which does not need any information from prior motion planning in configuration space and actuation space~\cite{webster2010design}, but only a fixed trajectory considering the patient's anatomy and the HRC's structural features. The HTPC utilizes the analytical Jacobian matrix calculated from the PCC-based kinematics model to efficiently solve its inverse kinematics through an optimal controller. A Gaussian progress regression (GPR)-based motion corrector is additionally applied to reduced the tracking errors induced by the unmodelled factors in the PCC-based kinematic model, such as cable elongation, actuation hysteresis and fabrication errors. 

\begin{figure}[h!]
    \centering
\includegraphics[width=1\columnwidth]{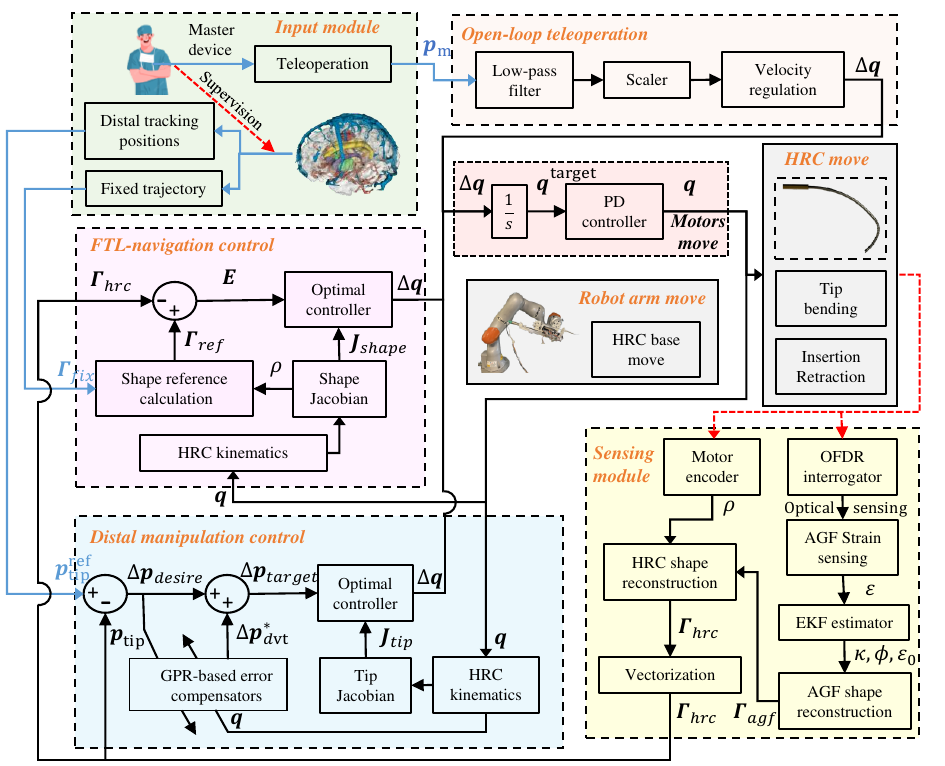}
    \caption{Overall HRC motion control architecture including the task-dependent motion control framework and the HRC shape sensing framework.}
    \label{control_framework}
\end{figure}

In addition, a master-slave control interface is included in the TDCF to manually control the HRC through its incremental motion to fulfill the control-requirement-3.
The overall HRC motion control architecture including the task-dependent motion control framework and the HRC shape sensing framework is shown in Fig.~\ref{control_framework}. 

\begin{figure}[h!]
    \centering
    \includegraphics[width=\columnwidth]{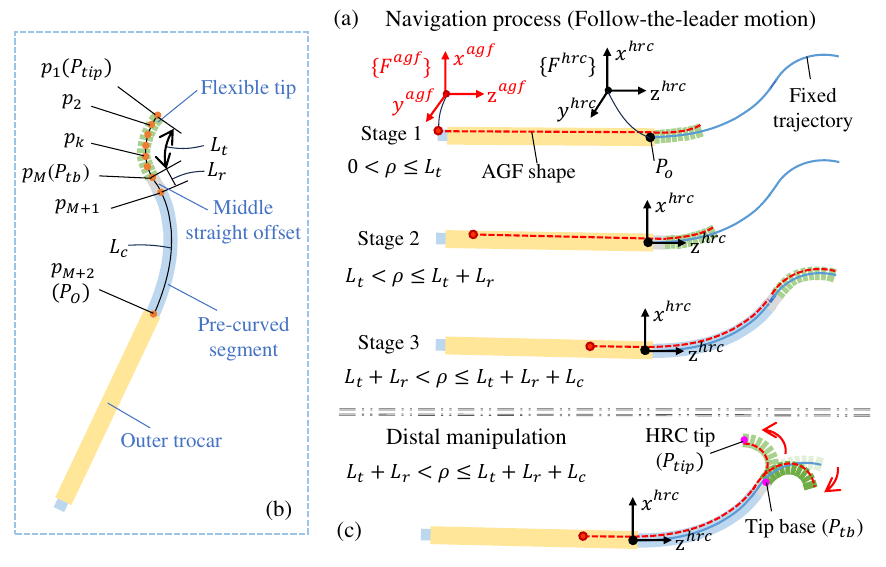}
    \caption{Illustrations of the key frames and positions used for FTL navigation and distal manipulation control: (a) exhibits the three stages regarding the insertion distance $\rho$ during the FTL navigation, showing the fixed trajectory and key frames used in the VLSC; (b) presents the marked shape points forming the HRC shape vector along the inner tube; and (c) demonstrates the geometric relationship between the based frame and tip position for the HTPC.}
    \label{HRC_control_robot_diagram}
    \vspace{-15 pt}
\end{figure}
\subsection{Variable-length shape controller (VLSC) for FTL-navigation}
\subsubsection{Shape feature Jacobian matrix }
According to the insertion distance ($\rho$), the FTL navigation is divided into three stages as shown in Fig.~\ref{HRC_control_robot_diagram}(a). During \textit{Stage-1} ($0 < \rho \leq L_t$), a total of $M$ discrete points are selected on the HRC shape with uniform spatial spacing $\Delta \hat{s}=\frac{\rho}{M-1}$, in which $p_1$ and $p_M$ coincide with $P_{tip}$ and $P_o$, respectively. When going into \textit{Stage-2} ($L_t < \rho \leq L_t+L_r$), $p_M$ is no longer coincident with the HRC's base ($P_o$), resulting in a total of $M+1$ points representing the HRC shape. For \textit{Stage-3} ($\leq L_t+L_r < \rho \leq L_t+L_r+L_c$), the distal end of the pre-curved segment is appointed as $p_{M+1}$ and the base position become $p_{M+2}$. 

Based on \eqref{global_hrc_shape} and given curve lengthes between these selected points along the HRC shape and the HRC tip position $P_{tip}$, the Cartesian coordinates of these selected points can be expressed in the global frame $\{F^{hrc}\}$ as following: 
\begin{equation}
    \boldsymbol{p}_k=\left[\begin{array}{lll}x_k & y_k & z_k\end{array}\right]^{\boldsymbol{\top}} \in \mathbb{R}^3
\end{equation}
Thus, the HRC shape vector can be formulated as: 
\begin{equation}
\begin{array}{l}
		\boldsymbol{\Gamma}_{sv}=
			\left\{
   {\begin{array}{*{1}{l}}
\begin{bmatrix}
\begin{smallmatrix}
    \boldsymbol{p}_1^{\boldsymbol{\top}} & \boldsymbol{p}_2^{\boldsymbol{\top}} & \ldots & \boldsymbol{p}_{M}^{\boldsymbol{\top}} 
    \end{smallmatrix}
\end{bmatrix}^{\boldsymbol{\top}}\in \mathbb{R}^{3M\times 1}\textit{, ~Stage-1} \\
\begin{bmatrix}
\begin{smallmatrix}
\boldsymbol{p}_1^{\boldsymbol{\top}} & \boldsymbol{p}_2^{\boldsymbol{\top}} & \ldots & \boldsymbol{p}_{M}^{\boldsymbol{\top}} & \boldsymbol{p}_{M+1}^{\boldsymbol{\top}}
\end{smallmatrix}
\end{bmatrix}^{\boldsymbol{\top}} \in \mathbb{R}^{3(M+1)\times 1} \textit{, ~Stage-2}\\
\begin{bmatrix}
\begin{smallmatrix}
\boldsymbol{p}_1^{\boldsymbol{\top}} & \boldsymbol{p}_2^{\boldsymbol{\top}} & \ldots & \boldsymbol{p}_{M}^{\boldsymbol{\top}} & \boldsymbol{p}_{M+1}^{\boldsymbol{\top}} & \boldsymbol{p}_{M+2}^{\boldsymbol{\top}}
\end{smallmatrix}
\end{bmatrix}^{\boldsymbol{\top}} \in \mathbb{R}^{3(M+2)\times1}\textit{, ~Stage-3}\\
\end{array}}
\right.
\end{array}
\end{equation}
Define the actuator space variables as:
\begin{equation}
    \boldsymbol{q}=\left[\begin{array}{lll}q_1 & q_2 & q_3\end{array}\right]^{\boldsymbol{\top}}=\left[\begin{array}{lll} \rho & \ell_1 & \ell_2\end{array}\right]^{\boldsymbol{\top}} \in \mathbb{R}^3,
\end{equation}
where $\rho$ is the insertion distance of the inner tube as well as $\ell_1$ and $\ell_2$ are the cable displacements for bending the flexible tip in XZ-plane and YZ-plane, respectively, the HRC
differential kinematics can be derived as:
\begin{equation}
\dot{\boldsymbol{\Gamma}}_{sv}=\boldsymbol{J}_{shape}(\boldsymbol{q}) \dot{\boldsymbol{q}}
\end{equation}
$\boldsymbol{J}_{shape}$ is the shape feature Jacobian matrix and can be constructed as:
\begin{equation}
\label{J shape}
\begin{array}{l}
		\boldsymbol{J}_{shape}=
			\left\{
   {\begin{array}{*{1}{l}}
\begin{bmatrix}
\begin{smallmatrix}
    \boldsymbol{J}_{1} & \ldots & \boldsymbol{J}_{k} &\ldots & \boldsymbol{J}_{M}
    \end{smallmatrix}
\end{bmatrix}^{\boldsymbol{\top}}\in \mathbb{R}^{3M\times 3}\textit{, ~Stage-1} \\
\begin{bmatrix}
\begin{smallmatrix}
\boldsymbol{J}_{1} & \ldots & \boldsymbol{J}_{k} & \ldots & \boldsymbol{J}_{M+1} 
\end{smallmatrix}
\end{bmatrix}^{\boldsymbol{\top}} \in \mathbb{R}^{3(M+1)\times 3} \textit{, ~Stage-2}\\
\begin{bmatrix}
\begin{smallmatrix}
\boldsymbol{J}_{1} & \ldots & \boldsymbol{J}_{k} & \ldots & \boldsymbol{J}_{M+2} 
\end{smallmatrix}
\end{bmatrix}^{\boldsymbol{\top}} \in \mathbb{R}^{3(M+2)\times3}\textit{, ~Stage-3}\\
\end{array}}
\right.
\end{array}    
\end{equation}
where $\boldsymbol{J}_{k}$ is the Jacobian element corresponding to the $k^{\text{th}}$ selected shape point and $k\in [1, M+2]$. It can be derived as: 
\begin{equation}
\label{J_i}
 	\boldsymbol{J}_{k}=\frac{\partial \boldsymbol{p}_k}{\partial \boldsymbol{q}}=
	\begin{bmatrix}
		\frac{\partial x_k}{\partial \rho} &  \frac{\partial x_k}{\partial \ell_1}  & \frac{\partial x_k}{\partial \ell_2} \\
		\frac{\partial y_k}{\partial \rho} &  \frac{\partial y_k}{\partial \ell_1}  & \frac{\partial y_k}{\partial \ell_2} \\
        \frac{\partial z_k}{\partial \rho} &  \frac{\partial z_k}{\partial \ell_1}  & \frac{\partial z_k}{\partial \ell_2} \\
	\end{bmatrix}
\end{equation}
The analytical form of each Jacobian element~\eqref{J_i} can be derived and is closed-form based on the kinematic model~\cite{yan2022continuum}.

\subsubsection{Generation of simultaneous shape reference based on a fixed trajectory}
The fixed trajectory is a safe trajectory between the skull incision and the target brain lesion which is prior determined from the patient-specific HRC design optimization. The design optimization is based on the patient's preoperative imaging and surgeons' guidance. 
The fixed trajectory is given in the form of tens of discrete points (defined as $\boldsymbol{\Gamma}_{fixed}$) with their curve lengths to the trajectory base. The arc interval between two adjacent points in the given fixed trajectory is $2.13$~mm defined in the HRC design optimizer. 
Then, a spatial curve with length of $\rho$ can be extracted from the fixed trajectory, starting from the fixed trajectory's base. Thank to the definition of FTL motion, the extracted spatial curve is exactly the reference shape for the HRC to achieve w.r.t a insertion distance $\rho$. CSI is implemented again to obtain the reference shape vector. The reference position in the reference shape vector corresponding to the $k^{\text{th}}$ selected HRC shape point can be calculated as:
\begin{equation}
    P_{kr}=\textit{CSI}({\boldsymbol{\Gamma}}_{fixed}, 2.13, \hat{s}_k)
\label{hrc_ref_shape}
\end{equation}
%
Then, the reference shape vector can be constructed as follows:
\begin{equation}
\begin{array}{l}
		\boldsymbol{\Gamma}_{ref}=
			\left\{
   {\begin{array}{*{1}{l}}
\begin{bmatrix}
\begin{smallmatrix}
    \boldsymbol{p}_{1r}^{\boldsymbol{\top}} & \boldsymbol{p}_{2r}^{\boldsymbol{\top}} & \ldots & \boldsymbol{p}_{Mr}^{\boldsymbol{\top}} 
    \end{smallmatrix}
\end{bmatrix}^{\boldsymbol{\top}}\in \mathbb{R}^{3M\times 1}\textit{, ~Stage-1} \\
\begin{bmatrix}
\begin{smallmatrix}
\boldsymbol{p}_{1r}^{\boldsymbol{\top}} & \boldsymbol{p}_{2r}^{\boldsymbol{\top}} & \ldots & \boldsymbol{p}_{Mr}^{\boldsymbol{\top}} & \boldsymbol{p}_{(M+1)r}^{\boldsymbol{\top}}
\end{smallmatrix}
\end{bmatrix}^{\boldsymbol{\top}} \in \mathbb{R}^{3(M+1)\times 1 } \textit{, ~Stage-2}\\
\begin{bmatrix}
\begin{smallmatrix}
\boldsymbol{p}_{1r}^{\boldsymbol{\top}} & \boldsymbol{p}_{2r}^{\boldsymbol{\top}} & \ldots & \boldsymbol{p}_{Mr}^{\boldsymbol{\top}} & \boldsymbol{p}_{(M+1)r}^{\boldsymbol{\top}} & \boldsymbol{p}_{(M+2)r}^{\boldsymbol{\top}}
\end{smallmatrix}
\end{bmatrix}^{\boldsymbol{\top}} \in \mathbb{R}^{3(M+2)\times 1 }\textit{, ~Stage-3}\\
\end{array}}
\right.
\end{array}
\end{equation}



\subsubsection{Closed-loop controller design for the VLSC}
After obtained the reference shape vector $\Gamma_{ref}$ and the actual shape vector $\Gamma_{hrc}$, the shape tracking error can be defined as$\Delta\boldsymbol{\Gamma}_{shape}=\boldsymbol{\Gamma}_{ref}-\boldsymbol{\Gamma}_{hrc}$. The closed-loop shape controller is formulated as an optimization problem as follows:
\begin{equation}
\label{shape controller}
\begin{aligned} 
&{\boldsymbol{\dot{q}}} = \argmin(
   \lambda_{track} \left \| {{ \Delta\boldsymbol{\Gamma}_{shape}} - \boldsymbol{J}_{shape}(\boldsymbol{q})} \cdot {\boldsymbol{\dot{q}}}  \right \| +
 	\lambda_{motion}  \left \| {\boldsymbol{\dot{q}}} \right \|) \\
&\begin{array}{l@{\quad}l@{}l@{\quad}l}
\text{s.t.} & {\bf{A}} \cdot \boldsymbol{\dot{q}} \leq {\bf{b}} \\
     &\boldsymbol{lb} \leq \boldsymbol{\dot{q}} \leq \boldsymbol{ub}\\
\end{array}
\end{aligned}
\end{equation} 
where 
\begin{equation}
	{\bf{A}}=
	\begin{bmatrix}{}
 \begin{smallmatrix}
			1& 0& 0\\
			-1& 0& 0 \\
                0& 1& 0\\
			0& -1& 0 \\
			0& 0& 1 \\
                0& 0& -1 \\
\end{smallmatrix}
	\end{bmatrix} 
\quad
	{\bf{b}}=
	\begin{bmatrix}{}
 \begin{smallmatrix}
 	q(1)_{ub}-q(1)\\ 
        -(q(1)_{lb}-q(1))\\
	q(2)_{ub}-q(2)\\ 
        -(q(2)_{lb}-q(2))\\
        q(3)_{ub}-q(3)\\ 
        -(q(3)_{lb}-q(3))\\
         \end{smallmatrix}
	\end{bmatrix}
\label{shape control A and b}
\end{equation}
$\boldsymbol{A}$ is coefficient matrix and $\boldsymbol{b}$ is the constraint vector regarding the overall actuator variables, which guarantees that the HRC is not over-actuated causing damage to itself. $\boldsymbol{lb}$ and $\boldsymbol{ub}$ are the lower and upper boundaries for the solved incremental value of the actuator variables ($\dot{\boldsymbol{q}}$), respectively.  
$\lambda_{track}$ and $\lambda_{motion}$ are the non-zero constants that respectively accelerate the shape tracking convergence and minimize $\boldsymbol{\dot{q}}$. In this work, $lb$ and $ub$ were set to $\left[-0.5\quad-0.3\quad-0.3\right]^{\boldsymbol{\top}}$ and ${\left[ 0.5\quad 0.3 \quad 0.3 \right]}^{\boldsymbol{\top}}$, respectively, and $\lambda_{track},\lambda_{motion}$ were set to $3$ and $0.5$, respectively based on the actual experimental performance.

\subsection{Distal manipulation control with target motion correction}
When performing distal manipulation which requires large-angled bending of the flexible cannula tip and may withstand interactions with the lesion tissue, the PCC kinematic model-based controller would be inefficient because the unmodelled factors degrades the model accuracy in this condition.
To address this problem and satisfy the \textit{control-requirement-2},  
GPR-based error compensators were embedded into the analytical Jacobian-based optimal control scheme to predict the tracking errors caused by the unmodelled factors in advance. Then the optimal controller can further reduce the steady tracking errors without increasing the converging steps to satisfy the required distal positioning accuracy ($<1.5$ mm). 
\subsubsection{GPR-based online correction on desired tip motion}
The regular Jacobian-based inverse kinematics controller following the control law, $\Delta \boldsymbol{q}^{t+1}=\boldsymbol{J}^{\dagger}(\boldsymbol{q}^{k})\Delta \boldsymbol{p}_{desire}^{t+1}$. Once a vector of incremental actuation parameters ($\Delta \boldsymbol{q}_{t+1}$) was executed, there will be a corresponding incremental tip motion ($\Delta \boldsymbol{p}_{actual}^{t+1}$) carried out. Thus, a deviation between the actual tip motion and the desired tip motion is generated and recorded as $\Delta \boldsymbol{p}_{dvt}^{t+1}$ and $\Delta \boldsymbol{p}_{dvt}^{t+1}=\Delta \boldsymbol{p}_{desire}^{t+1}-\Delta \boldsymbol{p}_{actual}^{t+1}$. Therefore, the following non-linear mapping holds: 
\begin{equation}
\Delta \boldsymbol{p}_{dvt} =
\tilde{\mathcal{F}}\,(
\begin{matrix}
\boldsymbol{q}\textit{,} & \Delta \boldsymbol{p}_{desire} 
\end{matrix}
)
\label{error_compensator_model_0}
\end{equation}
However, it is not only extremely difficult to analytically model the non-linear relationship $\tilde{\mathcal{F}}$ but challenging for data-driven approaches due to its computational complexity and limited training data available.
Alternatively, considering that the inaccuracies and uncertainties of the PCC-based HRC kinematic model are mainly related to the flexible cannula tip and the cable-driven mechanism, the model $\tilde{\mathcal{F}}$ is simplified and divided into two independent models as follows:
\begin{equation}
\begin{array}{c}
\Delta x_{dvt}=  
\tilde{\mathcal{F}}_x\,(
\begin{matrix}
\ell_1 \textit{,} & \ell_2\textit{,}  &\Delta x_{desire} 
\end{matrix}
) \\
\underbrace{
\Delta y_{dvt}}_{\text{Output}}=  
\tilde{\mathcal{F}}_y\,
\underbrace{
(
\begin{matrix}
\ell_1 \textit{,} & \ell_2\textit{,}  &\Delta y_{desire} 
\end{matrix} ) }_{\text{Input}}
\end{array}
\label{error_compensator_model_1}
\end{equation}
GPR techniques~\cite{rasmussen2006gaussian} are selected to learn the two non-linear functions $\tilde{\mathcal{F}}_x$ and $\tilde{\mathcal{F}}_y$ in~\eqref{error_compensator_model_1} and predict the deviations $\Delta x_{dvt}$ and $\Delta y_{dvt}$ online, enabling the correction for the target tip motion which can reduce the distal tracking error. To ensure the tracking stability and smoothness, the correction law is designed to adapt to the desired tip motion and formulated as:   
\begin{equation}
\label{feedfarward law}
    \Delta \boldsymbol{p}_{\text{target}}^{} = \Delta \boldsymbol{p}_{\text{desire}}^{} + \lambda_{dvt}
    \begin{bmatrix}
          \lvert \Delta x_{\text{desire}}^{}\rvert\Delta x_{dvt}  \\
          \lvert \Delta y_{\text{desire}}^{}\rvert\Delta y_{dvt} \\
            0
    \end{bmatrix}
\end{equation}
where $\lambda_{\text{dvt}}\in [0.5, 1.5]$ is a constant tuned empirically which can scale the compensated motion based on the actual control performance.  

In terms of the learning and prediction using the GPR and taking the model $\tilde{\mathcal{F}}_x$ as an example, the input of the training data-set is $\mathcal{X}=\{[\ell_1, \ell_2, \Delta x_{desire}]^k\}\in \mathbb{R}^{N_r \times 3}$ and the output is $\mathcal{Y}=\{ [\Delta x_{{dvt}}]^k \} \in \mathbb{R}^{N_r \times 1} $, where $k=1,\cdots,N_r$. The initial data-set is the observed one during the initialization of the distal manipulation using the controller~\eqref{tip controller} without the correction, and then it is updated online using the latest data pair. In this manner, the model will be adaptive to the latest state of the robot without increasing the dimension of the data-set which will slow down the computing speed of the GPR. For simplicity, we use $\mathbf{x}$ and $\mathbf{y}$ to donate the input and output of the learning model, respectively. The nonlinear function $\mathbf{y}= \tilde{\mathcal{F}}_x (\mathbf{x}) + \epsilon$ is approximated as a Gaussian process, where $\epsilon$ is a white Gaussian noise with zero mean and variance $\sigma_n^2$. Such that the model output $\mathbf{y}$ can also be described as a Gaussian distribution: 
\begin{equation}
\mathbf{y} \sim \mathcal{N}
\left(
\mathbf{0}, \quad \mathbf{K}\left({\mathcal{X}}\textit{,} {\mathcal{X}} \right) + \sigma_n^2\mathbf{I}
\right)
\end{equation}
where $\mathbf{K}\left({\mathcal{X}}\textit{,} {\mathcal{X}} \right) $ is the covariance matrix computed using a given covariance function and $\mathbf{I}$ is an identity matrix. It is worth noting that the zero-mean prior is applied for this Gaussian distribution.
The square exponential (SE) kernel is adopted to calculate the covariance element $k\left(x, x^{\prime}\right)$ in the covariance matrix and is represented as:
\begin{equation}
k\left(x, x^{\prime}\right)=\sigma_s^2 \exp \left(-\frac{1}{2}\left(x-x^{\prime}\right)^T \mathbf{\lambda}\left(x-x^{\prime}\right)\right)
\end{equation}
where $\sigma_s^2$ is the signal variance, and $\mathbf{\lambda}=\operatorname{diag}\left(\left[l_1^2, l_2^2, l_3^2\right]\right)$ is the length scale matrix acting on each column of the input data-set $\mathcal{X}$ individually. 
$\mathbf{\lambda}$, $\sigma_s$ and $\sigma_n$ are the hyperparameters which are automatically determined during the regression process through optimization methods towards maximizing the negative log marginal likelihood.
When making a prediction given a query input vector $\mathbf{x}^*\in \mathbb{R}^{1\times3}$, the predicted mean output value $m(\mathbf{x}^*)$ and its variance $V(\mathbf{x}^*)$ can be yielded as:
\begin{equation}
\begin{aligned}
m\left(\mathbf{x}^*\right) & =k^T\left(\mathcal{X}, \mathbf{x}^*\right)\left(K(\mathcal{X}, \mathcal{X})+\sigma_n^2 \mathbf{I}\right)^{-1} \mathbf{y}=k^T\left(\mathcal{X}, \mathbf{x}^*\right) \mathbf{\alpha} \\
V\left(\mathbf{x}^*\right) & =k\left(\mathbf{x}^*, \mathbf{x}^*\right)- 
 \mathbf{k}^T\left(\mathcal{X}, \mathbf{x}^*\right)\left(K(\mathcal{X}, \mathcal{X})+\sigma_n^2 I\right)^{-1} \mathbf{k}\left(\mathcal{X}, \mathbf{x}^*\right)
\end{aligned}
\end{equation}
where $\mathbf{\alpha}$ denotes the so-called prediction vector.

For real-time implementation, incremental learning strategy is utilized for updating the two GPR-models. As aforementioned, the update of the training data-set is straightforward, but the update of the covariance matrix is more complicated due to the $\mathcal{O}(N^3)$ complexity for computing the prediction vector $\mathbf{\alpha}$. Cholesky decomposition method is used to calculate $\mathbf{\alpha}$ to improve the computing speed so as to achieve the online learning.

\subsubsection{Closed-loop optimal controller formulation}
The adoption of the analytical Jacobian matrix from the PCC-based kinematic model in the closed-loop controller eliminates the need for prior heuristic exploration and improves the computational efficiency compared to using the data-driven Jacobian~\cite{zhang2024continuum}.  
During the runtime of the distal manipulation, the HTPC is firstly initialized without the desired motion correction by distal tracking with $N_r$ steps, and then the two correction models~\eqref{error_compensator_model_1} are participated into the HTPC and updated step by step. 
The closed-loop controller is formulated as an optimization problem and is solved via quadratic programming:
\begin{equation}
\label{tip controller}
\begin{aligned} 
& \Delta\boldsymbol{q}^{t+1}= \argmin
  \left \| {{ \Delta\boldsymbol{p}_{\text{target}}^{t+1}} - \boldsymbol{J}_{\text{tip}}(\boldsymbol{q}^{t})} \cdot \Delta\boldsymbol{q}^{t+1}  \right \| \\
& \begin{array}{l@{\quad}l@{}l@{\quad}l}
\text{s. t.} & {\bf{A}} \cdot \Delta\boldsymbol{q}^{t+1} \leq \bf{b}^{t+1} \\
     &\boldsymbol{lb} \leq \Delta\boldsymbol{q}^{t+1} \leq \boldsymbol{ub}\\
     &\Delta\boldsymbol{p}_{\text{target}}^{t+1}=
			\left\{ {\begin{array}{*{20}{l}}
					\textit{\eqref{feedfarward law}} & t+1 \geq N_{r}\\ 
					\Delta\boldsymbol{p}_{\text{desire}}^{t+1} & t+1 < N_{r}\\ 
			\end{array}} \right.
\end{array}
\end{aligned}
\end{equation}
\subsection{Incremental motion teleoperation}

A master haptic device (Touch, 3D Systems, US) is selected to record the user's motions in real-time. During the teleoperation, the position data in master device's Cartesian coordinate system ($\boldsymbol{p}_m$) is first filtered to eliminate high-frequency noise. The incremental motion control is preferable in our master/slave system given the slow velocity of the HRC \cite{kim1987comparison}. Accordingly, the position data are scaled and mapped to the incremental motion commands ($\Delta \boldsymbol{q}$), which are sent to the motors and drive the flexible cannula tip. A trapezoidal velocity profile is used in each time interval with specific velocity regulation to ensure safe operation. 

\section{Experiment and results}

\subsection{Experimental setup}

\begin{figure}[h!]
	\centering
	\includegraphics[width=\columnwidth]{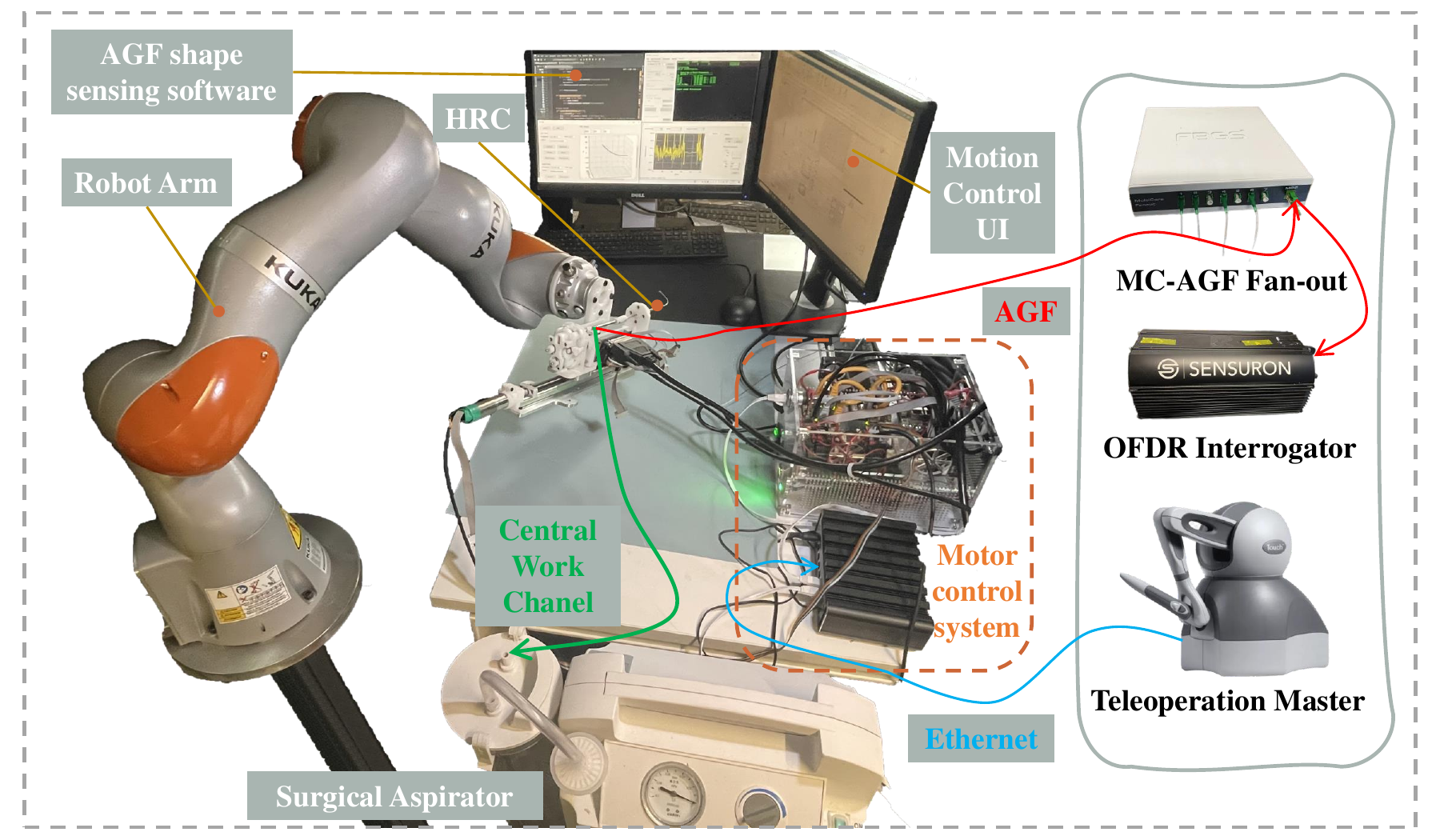}
	\caption{Experimental setup for the continuum robotic cannula.}
	\label{experimtenal setup}
\end{figure}
The experimental setup was developed, shown in Fig.~\ref{experimtenal setup}, which consisted of a patient's customized HRC, a compact cannula actuation system mounted on a robot arm (LBR iiwa 7 R800, KUKA, Germany), a motor control system, an FBG sensing system including a customized AGF shape sensor integrated into the HRC and connected to a fan-out box (FBGS, Belgium), and an OFDR interrogator (Sensuron), a master device for teleoperation (Touch, 3D Systems, US) and a surgical aspirator (YX932S, SMAF, China). 
The shape sensing and control were implemented in Simulink through two computers communicated via Ethernet. The computers are from HP with Intel(R) Core(TM) i7-12700H CPU @4.7GHz and 32 GB RAM. The communication between the computer and the motor controller (EPOS 4, Maxon, Swiss) and the touch master was based on EtherCat and serial communication, respectively. The control of the surgical aspirator was through a foot-pedal and the robot arm was operated in joint-position control mode.

\subsection{Shape-sensing evaluation}

\subsubsection{Static evaluation: shape sensing precision of the shape sensor}
\begin{figure}[h!]
	\centering
	\includegraphics[width=\columnwidth]{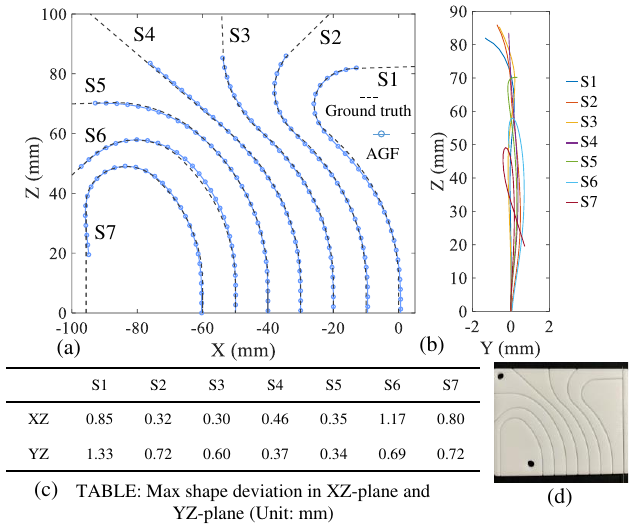}
	\caption{Experimental results and setup for evaluating the shape sensing performance of the AGF-based shape sensor. (a) Measured shape sensor shapes compared with the ground truth shapes in XZ-plane. (b) Measured shape sensor shapes in YZ-plane. (c) Maximum deviations for the measured shapes in XZ-plane and YZ-plane, respectively. (d) 3D-printed evaluation template.}
	\label{fbg result 1}
\end{figure}

To examine the shape sensing precision of the proposed AGF-based shape sensor, a 3D-printed resin plate with known shape grooves was used (Fig.~\ref{fbg result 1}(d)). These grooves (width of $0.8$~\text{mm} and depth of $1.5~\text{mm}$) features two constant curvature curves with same proximal curve but different distal curve in terms of curvature and direction. All the distal curves have the same length as the flexible cannula tip while the proximal curves keep the same shape as the pre-curved cannula body. The shapes measured by the shape sensor are plotted in Fig.~\ref{fbg result 1}(a) and (b), compared with the ground truths which are the grooves' shape. It should be noted that all the $7$ shapes are planer, leading to a zero-value in Y-coordinate for all the ground truth shapes. However, the deviations for the measured sensor shape shown in Fig.~\ref{fbg result 1}(a) are mainly due to the gap between the sensor and the groove's bottom. As shown in the table of Fig.~\ref{fbg result 1}(c), the mean shape deviation in XZ-plane is $0.61$~mm , and the maximum deviation ($1.17$ mm) was occurred when measuring the groove S6 which is mainly due to the slightly twist of the shape sensor when inserting it into the groove. Furthermore, the shape deviations in YZ-plane have a mean value of $0.68$~mm and a maximum of $1.33$~mm which is occurred for the groove S1 measurement. This is because the highly curved S-shape of the S1 groove forced the shape sensor segment which underwent the bending direction change going out of the groove. Overall, the shape sensor using the proposed shape sensing algorithms exhibited relatively high shape sensing accuracy with mean error $< 1 \text{mm}$, compared with the state-of-the-art CSR shape sensing solutions. The accuracy is promising and potentially sufficient for neurosurgical procedures, compared with the targeting accuracy achieved by the cutting-edge neurosurgical robots.

\subsection{FTL-navigation control validation}
\begin{figure}[h!]
	\centering
	\includegraphics[scale=0.8]{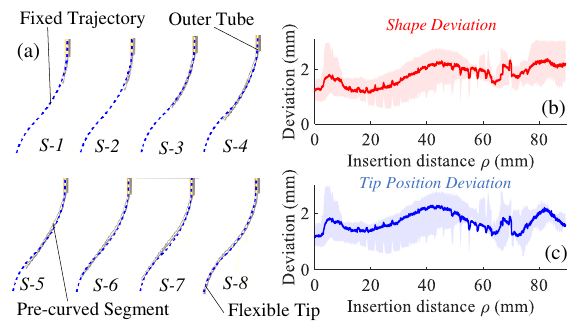}
	\caption{Validation for the VLSC controller regarding the FTL-navigation. (a) Selected FTL deployment demonstrations. (b) and (c) present the error analysis for shape deviation and tip position deviation, respectively.}
	\label{FTL_error1}
\end{figure}

The VLSC was validated in this experiment and the results are shown in Figure~\ref{FTL_error1}. Eight insertion steps ($S1-S8$) were selected for the FTL navigation demonstration of the HRC prototype controlled via the VLSC (see Fig.~\ref{FTL_error1}(a)).
The shape deviation at a specific insertion distance is defined as the maximum lateral deviation from the actual HRC shape to the fixed trajectory. And the tip deviation is defined as the distance between the tip position and the corresponding position in the fixed trajectory according to a specific insertion distance.
The experiment was repeated three times and the experimental results are shown in Figure~\ref{FTL_error1}(b) and (c). 
It can be seen that the maximum mean shape deviation was 2.38~mm with its root-mean-square-error (RMSE) of 0.30~mm, while the maximum mean tip deviation was also 2.28~mm with RMSE of 0.29~mm. The red and blue shaded error bars respectively show that the maximum shape deviation and maximum tip deviation were less than 3.00 and 2.99~mm during the 3 times FTL navigation coordinated by the VLSC. The maximum shape deviation occurred at $\rho \approx 83.10$~mm (\textit{S-7}) and tip position errors occurred at $\rho \approx 82.00$~mm (\textit{S-7}). These results validated that the VLSC is effective and stable to control the HRC to implement FTL navigation, given the shape feedback by the AGF shape sensor. These results also demonstrated the FTL deployment capability of the HRC. The deviations are mainly due to the curvature of the pre-curved segment has been reduced after multiple extensions and retractions during prior experimental trials, leading to an inevitable deviation between the actual HRC's configuration and the fixed trajectory. The bending angle of the pre-cureved segment with respect to the fully extended out condition reduced by around $3-5^{\circ}$ and was stable after around first 10 times extensions and retractions. This issue will be addressed in future work by compensating a bending angle of $3-5^{\circ}$ in the shape-setting process and initialize the HRC after 10 times fully extension and retraction process. 

\subsection{Distal manipulation control validation}

To evaluate the performance of the hybrid controller for distal manipulation, two desired trajectories, namely a circle trajectory and an infinity trajectory, were tested in free environment and an agar-based brain phantom, respectively. The actual HRC tip positions were measured via the proposed shape sensing solution by extracting the tip position from the measured HRC shape. Each trajectory was tracked and followed by the HRC for two times without and with the target motion correction, respectively, and the target was moving at a consistent speed during the tracking task.
\subsubsection{Circle trajectory following results in free environment}
\begin{figure}[h!]
	\centering
	\includegraphics[width=\columnwidth]{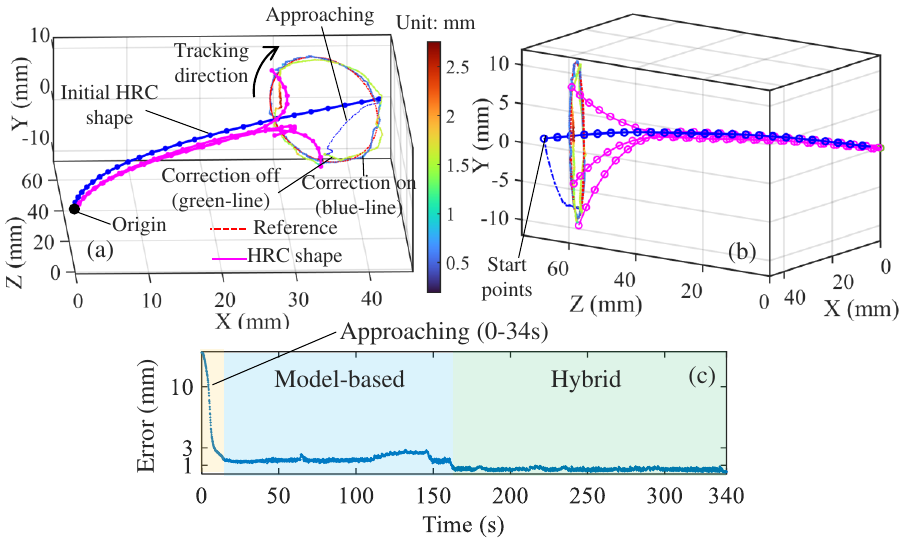}
	\caption{(a) and (b) show the circle trajectory tracking results under the distal manipulation controller in two views. The footprints of the HRC tip are plotted for the tracking with and without the target motion correction. (c) Shows the tracking error for the approaching stage, distal manipulation control with the target motion off and on, respectively.}
	\label{ex control free env}
\end{figure}

The circle trajectory was selected in the HRC's whole workspace with a diameter of $20 \text{mm}$. As shown in Fig.~\ref{ex control free env}(a) and (b), the HRC tip was controlled by the distal manipulation controller without the target motion correction for approaching stage the lowest position of the circle trajectory and following the circle trajectory for a round. Leveraging the data obtained during the first round tracking, the GPR model was initialized. Then, the HRC was commanded to follow the same trajectory for a second round with the presence of the GPR-based target motion correction. The HRC tip footprints are plotted with gradual change of color. Large tip following errors can be found at the segments with red color while small errors can be found with blue color. The tip following error represents the Euclidean distance from HRC tip position to the closest point on the desired trajectory. It can be seen from the Fig.~\ref{ex control free env}(c) that the optimization-based distal manipulation controller is effective and achieved a targeting error of $1.62$ mm for the first tracking point in the desired trajectory, it also achieved the trajectory following performance with RMSE of $2.20$ mm and maximum error of $3.15$ mm. Regarding the trajectory following performance using the target motion correction, it can be seen from the Fig.~\ref{ex control free env}(a) and (b) that the tracking footprints are more smooth and closer to the desired trajectory compared with the results obtained with the absence of the target motion correction. Fig.~\ref{ex control free env}(c) shows that the maximum error with the target motion correction is $1.15$ mm and the RMSE has been improved of $70\%$ compared with the following results without the target motion correction.

\subsubsection{Infinity trajectory following results in a brain phantom}
\begin{figure}[h!]
	\centering
	\includegraphics[width=\columnwidth]{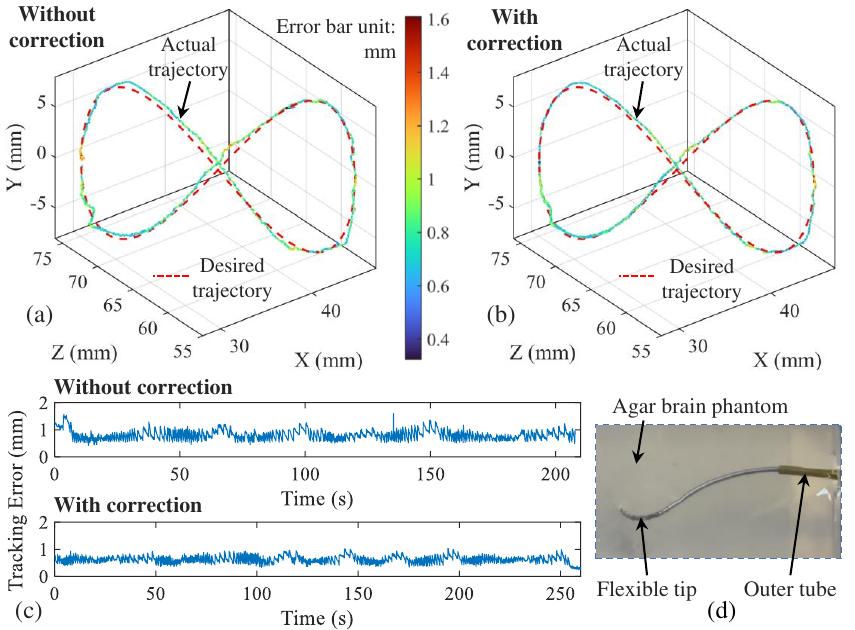}
	\caption{Footprints of the HRC tip for the infinity trajectory following in the brain phantom without (a) and with (b) the target motion correction. (c) The trajectory following error. (d)The agar-based brain phantom used for distal manipulation evaluation.}
	\label{ex control agar}
\end{figure}

Next, the distal manipulation controller was further demonstrated in the a brain phantom made of $0.15\%$ by weight agar which has similar mechanical property of the human brain. A planer infinity trajectory was extracted in the overall tip space of the HRC. The inner cannula was firstly fully inserted into the brain phantom and then was controlled to following the infinity trajectory without and with the target motion correction. Excluding the approaching stage, the maximum errors are $1.87$ mm and $1.28$ mm for the following results without and with the target motion correction, respectively, with corresponding RMSEs of  $0.96$ mm and $0.70$ mm, respectively (See Fig.~\ref{ex control agar}). These results demonstrated the feasibility of the optimization based controller for distal manipulation and the effectiveness of the GPR-based target motion correction. When the flexible cannula tip was bent to a large bending angle (See the upper left segment of the infinity trajectory shown in Fig.~\ref{ex control agar}(a) and (b)), changed the bending direction (See the corners of the actual trajectory), and closed to the zero-bending position, the GPR-model can improve the control performance in terms of accuracy and smoothness. This is reasonable that the GPR-model learnt the kinematics uncertainties well especially for the actuation cable hysteresis. The results also proved the strong robustness of the hybrid controller for distal manipulation and the FBG shape sensing inside the brain phantom.     

\subsection{Demonstration of ICH evacuation in a brain phantom}
\begin{figure}[htbp]
	\centering
	\includegraphics[width=1\columnwidth]{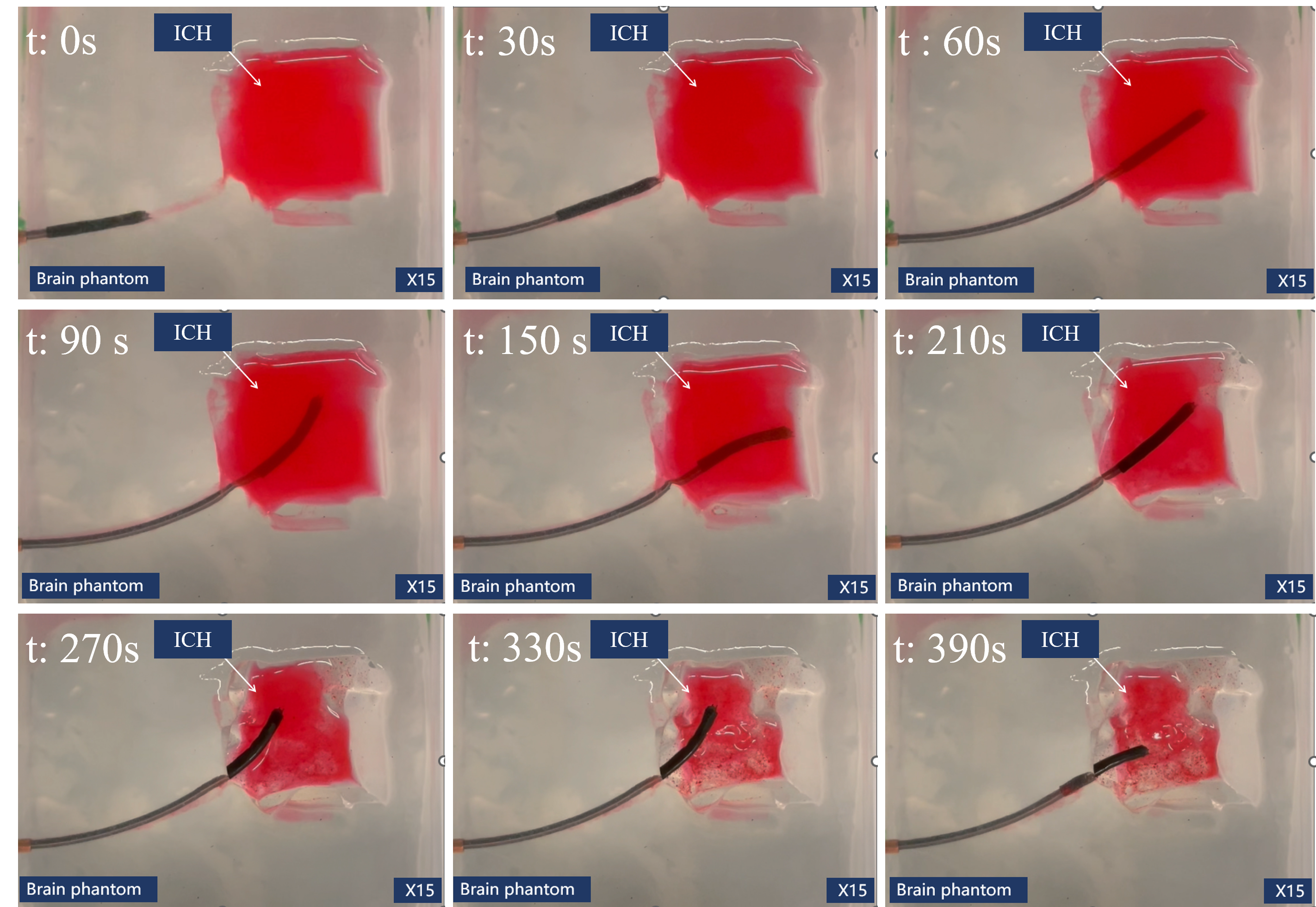}
	\caption{Demonstration for phantom ICH aspiration.}
	\label{suction experiment}
\end{figure}

To demonstrate the feasibility of the HRC, a brain phantom made of $0.15\%$ by weight agar was developed with a $35*35*35\text{mm}$ pool manually created. The deep pool was filled of the blood-liked liquid in red color made by $0.05\%$ by weight agar, serving as the hemorrhage.  
A soft thermoplastic polyurethane (TPU) sheath with OD of 2.3~mm and wall thickness of 0.1~mm was put over the flexible cannula tip, to seal the notched tube and facilitate the aspiration. The central working channel was serving as the aspiration conduit for the passage of aspirated blood, connecting the surgical aspirator by its proximal end.
The HRC was controlled to navigate into the brain phantom and access to the simulated hemorrhage through the incremental motion teleoperation described in Section~4.4. As shown in Fig.~\ref{suction experiment}, the HRC was reached the most distal site of the hemorrhage and started to suction the blood at 60 s. The HRC motion and suction were manually controlled via the master device and the foot-pedal, trying to aspirate the hemorrhage as much as possible. Consequently, a $>90\%$ evacuation completeness was achieved, demonstrating the feasibility of the HRC for ICH evacuation. The suction process is shown in the attached video. It is worth to mention that the proposed closed-loop task-dependent control framework and the cannula shape feedback were not used in this phantom demonstration due to absence of the FBG shape sensor. This is because the plasticine can not remain the shape sensor tip in position when performing the suction. Detachable and biocompatible glue will be attempted for robustly gluing the shape sensor tip and the HRC tip fixture in the future. 

\section{Conclusion}
In this paper, we have proposed a new hybrid robotic continuum cannula integrated with an AGF shape sensor and a $0.85$ mm central working channel for neurosurgery, which has the outer diameter of $2.2$ mm. It is simultaneously capable of FTL motion and dexterous tip manipulation with the real-time shape feedback. The mechanical design of the robotic system has been presented including the new HRC with improved feasibility and the compact actuation system. A systematic shape sensing solution for the HRC was proposed in terms the shape sensor design, fabrication and integration with the HRC, the shape sensing algorithms and sequential calibration procedures specifically designed for the CSRs with initially curved shape. Sub-millimeter sensing accuracy was achieved in the experiments with a maximum feedback frequency of 50 Hz. A new task-dependent HRC motion control framework consisting of the VLSC and the HTPC for FTL navigation and dexterous distal manipulation, respectively, was proposed and demonstrated by experiments. The VLSC enabled the HRC to perform FTL navigation under real-time AGF shape feedback without prior configuration-space motion planning, with shape deviations below 3~mm, and the HTPC realized closed-loop distal manipulation that concurrently employs the pre-curved segment and the 2-DOF flexible tip, rather than the flexible tip alone as in our prior work~\cite{yan2022continuum}. GPR was adopted in the HTPC to predict the tracking error in advance according to the target tip motion and the states of the actuator variables, reducing the maximum tracking error by $63\%$ and $32\%$ in free environment and brain phantom, respectively. ICH evacuation was demonstrated in a brain phantom, which demonstrated the feasibility of the proposed HRC. In the future work, more comprehensive evaluation of the HRC system will be conducted regarding the shape sensing in more different environment considering the temperature changes and closed-loop implementation in human and animal cadaver models. Besides, researches on the registration between the cannula and the patient will be carried out and the HRC system will be implemented into other potential surgical tasks, such as skull base surgery and trans-oral surgery.

\bmsubsection*{Author Contributions}

Junyan Yan: Methodology, investigation, writing – original draft. Gang Zhang: Writing – review and editing. Yiang Lu, Jibiao Chen, Yufu Qiu, and Zhenyu Liu: Investigation. George Kwok Chu Wong, Yun-Hui Liu: Resources. Shing Shin Cheng: Resources, supervision

\bmsubsection*{Acknowledgments}
Research reported in this work was supported in part by Research Grants Council (RGC) of Hong Kong (CUHK 14217822, CUHK 14207823, CUHK 14211425, T45-401/22-N, and AoE/E-407/24-N) and in part by Innovation and Technology Commission of Hong Kong (MHP/096/22, ITS/235/22, ITS/224/23, ITS/225/23, ITS/353/24, and Multi-scale Medical Robotics Center (InnoHK initiative)).

\bmsubsection*{Conflicts of Interest}

The authors declare no conflicts of interest.

\bmsubsection*{Data Availability Statement}

Data sharing is not applicable to this paper.

\bibliography{References}


\end{document}